%% file: main.tex
\documentclass[10pt,twocolumn,letterpaper]{article}

 \usepackage[pagenumbers]{cvpr} 

\input{preamble}

\definecolor{cvprblue}{rgb}{0.21,0.49,0.74}
\usepackage[pagebackref,breaklinks,colorlinks,allcolors=cvprblue]{hyperref}

\def\confName{CVPR}
\def\confYear{2027}

\title{\method: Boosting Diffusion Transformers with Cross-Step Feature Forwarding
}

\author{Daniel Gilo$^{1}$ \qquad Noam Rotstein$^{1,2}$ \qquad Or Litany$^{1,2}$\\[4pt]
$^{1}$Technion \qquad $^{2}$NVIDIA
}

\makeatletter\newcommand{\teasercaptype}{\def\@captype{figure}}\makeatother   
\begin{document}
\twocolumn[{%
\renewcommand\twocolumn[1][]{#1}%
\maketitle
\vspace{-1.5em}
\begin{center}
\teasercaptype

\begin{minipage}[t]{0.525\textwidth}\vspace{0pt}\centering
\includegraphics[height=2.143in]{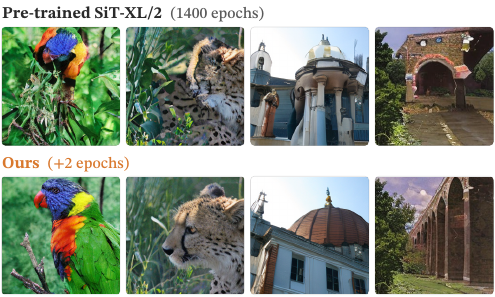}
\end{minipage}\hfill
\begin{minipage}[t]{0.465\textwidth}\vspace{0pt}\centering
\includegraphics[height=2.544in]{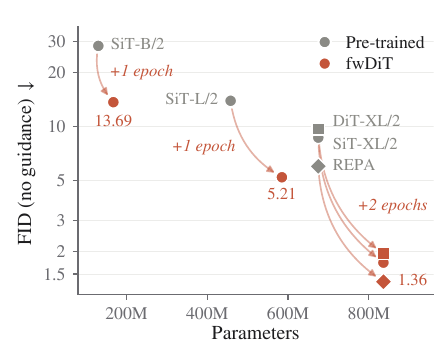}
\end{minipage}
\caption{Left: Samples of SiT-XL/2~\cite{ma2024sit} after 1400 epochs of training (top) and of our model after two more epochs of fine-tuning (bottom), from the same initial noise, both without guidance. Right: \method improves pre-trained DiTs of various sizes after brief fine-tuning (ImageNet $256{\times}256$). 
}
\label{fig:teaser}
\end{center}
\vspace{0.5em}
}]

\begin{abstract}
Diffusion transformers (DiTs) dominate visual generation, yet they still rely on guidance to produce high-quality samples, which comes with its own drawbacks.
We identify an overlooked bottleneck in the sampling process: each step computes rich internal features, yet consecutive steps communicate only through the much lower-dimensional sample space.
We propose \method, which forwards late-layer features from one sampling step to the next: a trainable projector maps them to forwarded features that are added to the model's input, and a LoRA adapter on the frozen pre-trained model learns to use them.
Remarkably, about two epochs of fine-tuning suffice to reduce the unguided ImageNet $256{\times}256$ FID of SiT-XL/2 from 8.67 to 1.74 and that of REPA from 6.00 to 1.36, outperforming the pre-trained models with classifier-free guidance (CFG) at a matched sampling budget.
Even shorter fine-tuning is effective: a single epoch allows SiT-L/2 to outperform the larger and longer-trained SiT-XL/2, and about half an hour on a single GPU more than halves the unguided FID of SiT-XL/2.
Interestingly, we find that the forwarded features alone, without the adapter trained to process them, dramatically improve the pre-trained model.
We further propose two inference-time knobs specific to our framework: adapter scaling, which controls the adapter's influence, and feature-space CFG (F-CFG), which amplifies the condition-specific component of the forwarded features.
We study their behavior and use them to further improve results, \eg, to 1.30 FID on REPA.
Beyond its strong performance and cheap adaptation, \method opens the door to studying information pathways in feature space to further improve DiTs.
For additional visualizations and code, visit our \href{https://danielgilo.github.io/fwdit/}{project page}.
\end{abstract}

\input{sections/intro}
\input{sections/related_work}

\input{sections/method}
\input{sections/experiments}

\input{sections/discussion}

\input{sections/conclusion}

{
    \small
    \bibliographystyle{ieeenat_fullname}
    \bibliography{references}
}

\clearpage
\appendix
\crefalias{section}{appendix}\crefalias{subsection}{subappendix}   
\input{sections/appendix}

\end{document}

%% file: preamble.tex
\usepackage{colortbl}
\definecolor{chaining}{gray}{0.92}   
\usepackage{wrapfig}  

\usepackage{microtype}

\usepackage{titletoc}

\renewcommand{\paragraph}[1]{\vspace{.5em}\noindent\textbf{#1}}

\usepackage{xspace}
\newcommand{\method}{fwDiT\xspace}   
\newcommand{\vx}{\mathbf{x}}
\newcommand{\vv}{\mathbf{v}}

\newcommand{\vh}{\mathbf{h}}
\newcommand{\vf}{\mathbf{f}}
\newcommand{\vZ}{\mathbf{Z}}

\newcommand{\vDelta}{\boldsymbol{\Delta}}

\AtEndPreamble{
    \crefname{appendix}{App.}{Apps.}
    \Crefname{appendix}{Appendix}{Appendices}
    \crefname{subappendix}{App.}{Apps.}
    \Crefname{subappendix}{Appendix}{Appendices}
}

\pdftrailerid{}

%% file: sections/intro.tex
\section{Introduction}
\label{sec:intro}

\begin{quote}
\begin{minipage}{\linewidth}   %
    \textit{``Those who cannot remember the past are condemned to repeat it.''}
    \vspace{-1em}
    \begin{flushright}
        \textemdash \textit{George Santayana, The Life of Reason}
    \end{flushright}
\end{minipage}
\end{quote}

\begin{figure*}[t]
    \centering
    \includegraphics[width=0.97\linewidth]{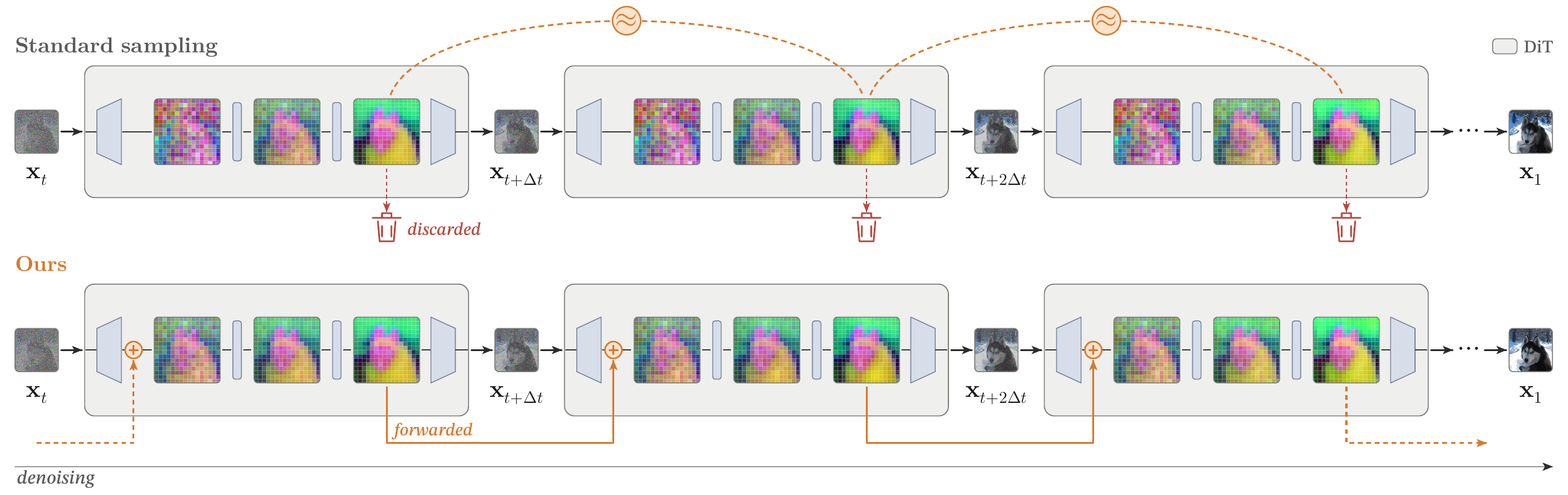}
    \caption{\textbf{Cross-step feature forwarding (schematic).} \emph{Top:} in standard sampling, consecutive steps communicate only through the low-dimensional sample $\vx_t$; the semantically rich late-layer features are discarded, and the next step recomputes nearly the same features from scratch. \emph{Bottom:} \method forwards them to the next step and adds them to its input tokens, so that its early layers already receive semantically rich features.}
    \label{fig:motivation}
\end{figure*}

In recent years, diffusion transformers (DiTs)~\cite{peebles2023scalable} have become the leading approach to visual generation.
Since their introduction, several works have proposed better architectures \cite{yao2025reconstruction, wang2026ddt} and training schemes~\cite{zheng2023fast, ma2024sit, yu2024representation}, significantly improving generation quality and training efficiency.
These approaches, however, require training a new model from scratch, which is expensive and time-consuming.
Moreover, the resulting models still rely heavily on inference-time guidance \cite{ho2022classifier, karras2024guiding} to produce high-quality results.
Guidance comes at a cost: it requires dedicating part of the training budget to an unconditional \cite{ho2022classifier} or weaker \cite{karras2024guiding} model, its strength and interval must be carefully tuned \cite{kynkaanniemi2024applying}, it adds network evaluations at sampling time, and it typically reduces sample diversity \cite{ho2022classifier, kynkaanniemi2024applying}.
In this work, we address both issues: a brief fine-tuning of an existing pre-trained DiT dramatically improves its \emph{unguided} performance, often beyond that of the guided model.

In diffusion sampling, consecutive denoising steps communicate only in \emph{sample space} (\cref{fig:motivation}, top): each step computes high-dimensional internal features and projects them to the much lower-dimensional sample space ($72{\times}$ fewer dimensions for standard XL-sized DiTs) as a noise or velocity prediction.
The next step then recomputes similar features from scratch for a nearly identical input: unable to remember the past, each step is condemned to repeat it.
Late-layer features were shown to carry rich semantic information that early layers lack~\cite{yu2024representation, jiang2025no, haghighi2026layersync, sobol2026realiz3d}; rather than discarding these features, we forward them to the next step and add them to its input tokens (\cref{fig:motivation}, bottom), \ie, the patch-embedded noisy sample.
We call this \emph{cross-step feature forwarding}, and our framework \method (read ``forward it'').

Teaching a pre-trained model to accept this input requires only a brief fine-tuning stage.
A trainable projector maps the late-layer tokens of one denoising step to \emph{forwarded features} for the next denoising step.
These are added to the input tokens, so they enter the network at its full hidden width rather than through the low-dimensional sample space, and a lightweight LoRA adapter~\cite{hu2021lora} learns to make use of them.
The projector and the adapter are trained jointly with the standard denoising objective, using a two-pass scheme~\cite{chen2022analog, jabri2022scalable, gilo2026flowbender, ghosh2026dino}: a first pass computes the features, which the second pass, on the same noisy input, receives and uses to predict the denoising target.
Remarkably, at a matched sampling budget, this brief adaptation is enough for SiT~\cite{ma2024sit} and REPA~\cite{yu2024representation} to outperform their \emph{guided} counterparts without any guidance: about two epochs of fine-tuning reduce the unguided FID of SiT-XL/2, pre-trained for 1400 epochs on ImageNet $256{\times}256$, from 8.67 to 1.74, and that of REPA from 6.00 to 1.36.
Even shorter fine-tuning is effective: a single epoch allows SiT-L/2 to outperform the larger and longer-trained SiT-XL/2, and about half an hour on a single GPU more than halves the unguided FID of SiT-XL/2.
Qualitative and quantitative results across backbones and model scales are shown in \cref{fig:teaser}.

Investigating this rapid improvement, we first verify that the forwarded features indeed carry semantic information that is largely absent from the model's input tokens (\cref{fig:z_pca}).
To isolate their contribution, we add them to the token stream of the \emph{pre-trained} model, without the adapter trained to process them.
Interestingly, the features alone dramatically improve the generative performance of the pre-trained model; we refer to them as \emph{enhancing features}.
We thus propose to control the strength of the LoRA layers with an \emph{adapter scale}, a novel inference-time knob that further improves generation without additional network evaluations.
Adapter scaling is especially effective at low sampling budgets, allowing our SiT-XL/2 to outperform the pre-trained model with only about 5\% of its sampling budget.

While \method is compatible with standard classifier-free guidance (CFG) in sample space, feature forwarding also enables guidance in feature space.
Our feature-space CFG (F-CFG) amplifies the condition-specific component of the forwarded features and, alone or with adapter scaling, further improves generation on all backbones, yielding our best results.

\makeatletter\par\penalty-100\begingroup\setlength{\dimen@}{4\baselineskip}\dimen@ii\pagegoal\advance\dimen@ii-\pagetotal\ifdim\dimen@>\dimen@ii\ifdim\dimen@ii>\z@\vfil\fi\penalty-\@M\fi\endgroup\makeatother   
To summarize, our contributions are:
\begin{itemize}
\item We introduce cross-step feature forwarding, which passes projected, semantically rich late-layer features from one sampling step to the next, rather than communicating only in the lower-dimensional sample space.
After a brief fine-tuning stage, our unguided models often outperform their guided pre-trained counterparts across backbones.
\item We show that feeding the forwarded features directly to the pre-trained model dramatically improves its image quality, even though it was not trained to process them. We thus propose \emph{adapter scaling}, a novel inference-time knob specific to our framework that controls the adapter's influence and further boosts performance without additional network evaluations or training.
\item We propose feature-space CFG, which applies guidance to the forwarded features rather than to the predicted velocity and, alone or with adapter scaling, improves FID on all backbones, reaching our best FID of 1.30 on REPA.
\end{itemize}

%% file: sections/related_work.tex
\section{Related Work}
\label{sec:related_work}

\paragraph{Diffusion models and guidance.}
Diffusion and flow-based generative models learn score or velocity fields that enable sampling from a target distribution \cite{song2020score, lipman2022flow}.
With sufficiently accurate estimates, their generated distributions approach the target distribution \cite{chen2022sampling}; in practice, however, diffusion models have relied on \emph{guidance} to produce high-quality, coherent samples since early on, starting with classifier guidance \cite{dhariwal2021diffusion}.
The most widespread form today is classifier-free guidance (CFG) \cite{ho2022classifier}, which extrapolates the conditional prediction away from an unconditional one, amplifying its condition-specific component.
CFG is used by most state-of-the-art models \cite{esser2024scaling, flux-3-image-klein-2026, xiang2026native, wan2025wan} and greatly improves visual quality, but it comes with several shortcomings.
First, guided sampling no longer targets the data distribution, nor even the sharpened conditional distribution it is often assumed to sample \cite{chidambaram2024does, bradley2024classifier}: it trades distribution coverage (sample diversity) for quality \cite{ho2022classifier}, and at high scales it produces oversaturated, off-manifold samples \cite{sadat2024eliminating, chung2025cfg++}.
Second, it is costly in practice: part of the training must be dedicated to the unconditional model, its strength and interval must be carefully tuned \cite{kynkaanniemi2024applying}, and each guided step requires an additional network evaluation.
Several variants have been proposed, e.g., Autoguidance \cite{karras2024guiding}, which extrapolates away from a weaker version of the model instead of an unconditional one, and guidance derived from perturbing the model's self-attention \cite{hong2023improving, ahn2024self}.
While some of these improve on CFG in certain regards, they share most of its fundamental shortcomings.

\paragraph{Diffusion without guidance.}
In light of these limitations, several works aim to remove the need for guidance at sampling time by training a single network to mimic the guided distribution, through distillation \cite{meng2023distillation}, a modified objective \cite{tang2025diffusion}, or a modified parameterization \cite{chen2025visual}.
This saves the additional network evaluations, but the target remains the guided distribution, with its diversity--quality trade-off.
Direct Discriminative Optimization \cite{zheng2025direct} instead fine-tunes a pre-trained model towards the data distribution with a GAN-like objective.
In contrast, our approach keeps the model's own objective and target distribution, and requires only a brief fine-tuning stage that teaches the pre-trained network to take as additional input features already computed in the sampling chain.
Concurrently to our work, \citet{ahn2026correction} train a separate corrector network that refines the denoiser's prediction several times per step; we discuss it in detail in \cref{app:correction}.

\paragraph{Late-layer features in DiTs.}
It was recently observed that the intermediate-to-late layers of DiTs carry substantially richer semantic information than their early layers~\cite{yu2024representation, sobol2026realiz3d}.
LayerSync~\cite{haghighi2026layersync} and SRA~\cite{jiang2025no} use these later layers as alignment targets for the early ones, supplementing the standard diffusion loss with an explicit alignment term.
While these significantly speed up training and improve generation quality, they train models from scratch with the modified objective, and similar alignment terms were seen to conflict with the denoising objective as training progresses~\cite{wang2026repa}.
In contrast, we directly provide the model with late-layer features computed at the previous sampling step as an additional input, via a short fine-tuning of a pre-trained model with its original, theoretically grounded training objective \cite{song2020score, lipman2022flow}.

\paragraph{Feature caching in diffusion models.} To avoid recomputing nearly identical features at nearby sampling steps, several works cache the features computed at one step and reuse them at later steps, both in U-Nets~\cite{ma2024deepcache, wimbauer2024cache} and in DiTs~\cite{zou2024accelerating, selvaraju2024fora, chen2024delta}. These methods speed up sampling, typically at a small cost in quality. In contrast, we forward the previous step's late-layer features as an additional input to the model: rather than saving computation, they significantly improve generation quality.

\paragraph{Self-conditioning in diffusion models.}
Several works in the diffusion literature suggest that a model's own previous-step output is an effective additional input to a subsequent application of the same network.
Self-conditioning~\cite{chen2022analog} provides the clean-sample estimate from the previous sampling step to the model as additional input, and is trained with a two-pass scheme in which a first pass on the same noisy input simulates the previous step's estimate.
In contrast, our method forwards high-dimensional internal features, rather than a sample-space estimate, directly into the next step's input tokens.
FlowBender~\cite{gilo2026flowbender} extends the idea to conditional generation: it combines an initial network prediction with the task's forward operator to derive a condition-deviation signal, which a subsequent network pass uses as additional input to produce a refined prediction.
RIN~\cite{jabri2022scalable} reuses the latent state of the previous sampling step to ``warm start'' the current one, within a dedicated architecture trained from scratch; our approach instead requires only a brief fine-tuning of existing pre-trained DiTs, the backbone of today's state-of-the-art diffusion models~\cite{flux-3-image-klein-2026, wan2025wan, xiang2026native, yu2024representation}.
A related concept is looped diffusion transformers~\cite{goyal2026elt, derakhshani2026lift, chng2026looped}, which refine hidden representations by repeatedly applying shared blocks within each denoising step, matching the performance of models with many more parameters.
Our approach instead realizes feature-space recurrence through the sampling loop itself, carrying representations across steps, and similarly lets smaller models match or surpass larger ones after a brief fine-tuning (\cref{fig:teaser}).

%% file: sections/method.tex
\section{Method}
\label{sec:method}

\begin{table}[t]
\centering
\small
\caption{FID-10k of SiT-XL/2 with and without guidance (50 Euler steps); \method after 1K fine-tuning iterations.}
\label{tab:knobs_1k}
\begin{tabular}{@{}c@{\hspace{5pt}}l c}
\toprule
& Method & FID-10k$\downarrow$ \\
\midrule
\multicolumn{3}{l}{\emph{w/o guidance}} \\
(a) & Pre-trained & 14.30 \\
\rowcolor{chaining} (b) & \method & 9.55 \\
\rowcolor{chaining} (c) & \method + AS ($s{=}0$, \ie pre-trained $+\,\vf$) & 5.42  \\
\midrule
\multicolumn{3}{l}{\emph{w/ guidance}} \\
(d) & Pre-trained + CFG ($w{=}1.5$) & 5.23 \\
\rowcolor{chaining} (e) & \method + F-CFG ($w{=}2$) & 4.91 \\
\rowcolor{chaining} (f) & \method + AS ($s{=}0.75$) + F-CFG ($w{=}2$) & 4.79 \\
\bottomrule
\end{tabular}
\end{table}

\begin{figure*}[t]
\centering
\includegraphics[width=\textwidth]{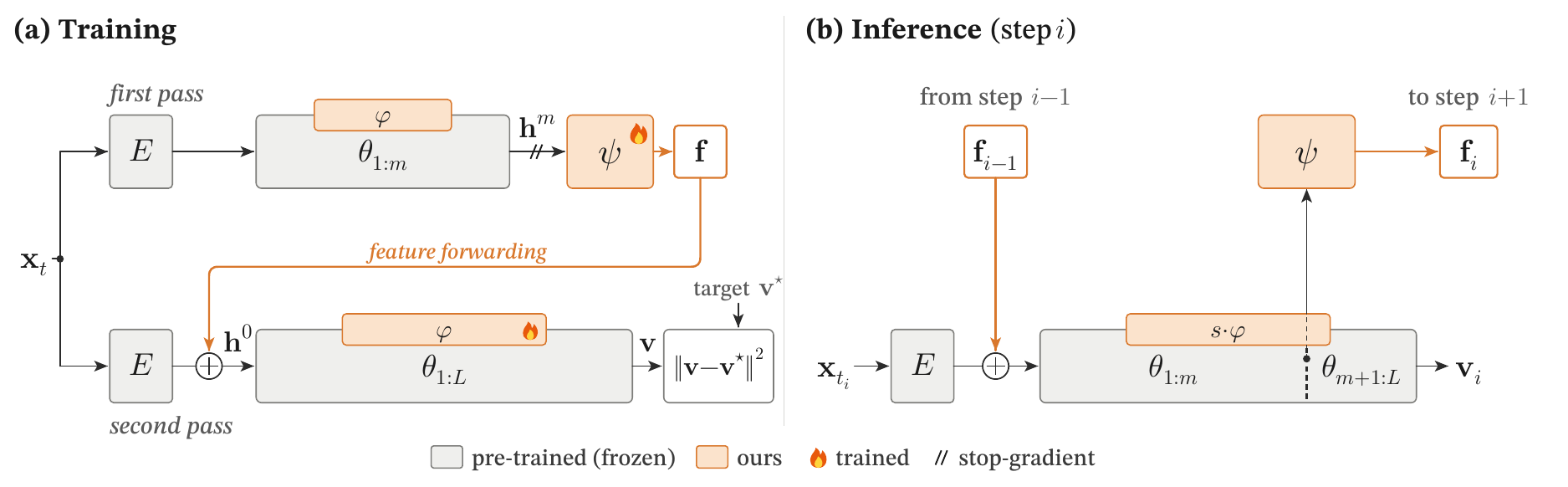}
\caption{\textbf{\method overview.} (a)~Training. A first pass through the first $m$ blocks of the frozen model, $\theta_{1:m}$, with the LoRA adapter $\varphi$ computes the hidden state $\vh^m$ under a stop-gradient; the feature projector $\psi$ maps it to the features $\vf$, which are added to the input tokens of a second, full pass ($\theta_{1:L}$) that predicts the velocity; $\varphi$ and $\psi$ are trained with its denoising loss. (b)~Inference. A single network pass per step reads the features $\vf_{i-1}$ of the previous step and branches at block $m$: the network predicts the velocity $\vv_i$, and $\psi$ produces the features $\vf_i$ for the next step. The adapter scale $s$ multiplies $\varphi$, interpolating between the pre-trained ($s{=}0$) and fine-tuned ($s{=}1$) weights.
}
\label{fig:method}
\end{figure*}

\subsection{Preliminaries}
We follow the Flow Matching formulation~\cite{lipman2022flow}. Noise $\vx_0 \sim P_0$ and data $\vx_1 \sim P_1$ are interpolated linearly,
\begin{equation}
\vx_t = t\,\vx_1 + (1-t)\,\vx_0 \quad \text{for } t \in [0,1],
\label{eq:interp}
\end{equation}
which defines a probability path $p_t$ from $P_0$ to $P_1$.

A network $\vv_\theta(\vx_t, t)$ is trained to regress the target velocity $\vv^\star = \vx_1 - \vx_0$ by minimizing
\begin{equation}
\mathcal{L}(\theta) = \mathbb{E}_{t,\, \vx_0,\, \vx_1} \big\| \vv_\theta(\vx_t, t) - \vv^\star \big\|^2.
\label{eq:fm_loss}
\end{equation}
Its minimizer is a velocity field whose ODE transports $P_0$ to $P_1$ with marginals $p_t$, and samples are generated by integrating this ODE from $t{=}0$ to $t{=}1$.

A Diffusion Transformer (DiT)~\cite{peebles2023scalable} maps $\vx_t$ to a grid of tokens of width $d$ with a patch embedding $E$ (which, for brevity, includes the positional embedding), processes them with $L$ transformer blocks, and maps the last hidden state $\vh^L$ to the predicted velocity with a linear layer.

\subsection{Cross-Step Feature Forwarding
}
\label{sec:token_space}

We propose \method, which fine-tunes a pre-trained model $\vv_\theta$ to accept forwarded features $\vf$, derived from the hidden state computed by a previous network evaluation.
Specifically, a trainable, dimensionality-preserving feature projector $\psi$ maps the output $\vh^m$ of the $m$-th transformer block to the features $\vf = \psi(\vh^m)$.
These enter the token stream of a subsequent network evaluation as a residual:
\begin{equation}
\vh^0 = E(\vx_t) + \vf,
\label{eq:token_input}
\end{equation}
where $\vh^0$ is the input to its first transformer block.

\paragraph{Training.}
To accept this residual input, we train a lightweight LoRA adapter~\cite{hu2021lora} $\varphi$ on the frozen pre-trained model, replacing each adapted weight $W_\ell$ by
\begin{equation}
W_\ell + B_\ell A_\ell,
\label{eq:lora}
\end{equation}
where $A_\ell$ and $B_\ell$ are trainable low-rank factors of rank $r$, and $B_\ell$ is initialized to zero.
Training inputs are constructed directly from noise--data pairs, without a sampling history, so features from a previous denoising step are not available.
We therefore approximate them with a two-pass procedure on the same noisy input, similarly to~\cite{chen2022analog, jabri2022scalable, gilo2026flowbender} (Fig.~\hyperref[fig:method]{\ref*{fig:method}a}): the first pass computes $\vh^m$ under a stop-gradient, and the resulting features $\vf$ are added to the input of the second pass.
The projector $\psi$ and the adapter $\varphi$ are trained jointly, end-to-end, with the denoising loss of the second pass.

\paragraph{Inference.}
At inference, a single network pass per step computes both the predicted velocity $\vv$ and the features $\vf$ for the next step, using the features from the previous step as its input (Fig.~\hyperref[fig:method]{\ref*{fig:method}b}).
Training approximates this setting: there, $\vf$ is computed without forwarded features as input, and from the same noisy input rather than from the previous step's; this train--test discrepancy works well empirically (\cref{tab:single_vs_two_pass}).

\paragraph{Feature projector.}
We design $\psi$ as a $K$-layer transformer, initialized from the weights of the last $K$ blocks of the pre-trained model, followed by a LayerNorm~\cite{ba2016layer} and a final $d{\times}d$ linear projection.
In both training and inference, $\vf$ is thus computed by the first $m$ network blocks followed by the $K$ projector blocks.

\method improves generation dramatically after as few as 1K training iterations: it reduces the FID-10k of SiT-XL~\cite{ma2024sit}, pre-trained for 7M iterations, from 14.30 to 9.55 (\cref{tab:knobs_1k}, (a)$\to$(b)).

\subsection{Adapter Scaling}
\label{sec:adapter_scaling}
\makeatletter\par\penalty-100\begingroup\setlength{\dimen@}{6\baselineskip}\dimen@ii\pagegoal\advance\dimen@ii-\pagetotal\ifdim\dimen@>\dimen@ii\ifdim\dimen@ii>\z@\vfil\fi\penalty-\@M\fi\endgroup\makeatother   %

\begin{figure}[t]
\centering
\includegraphics[width=\linewidth]{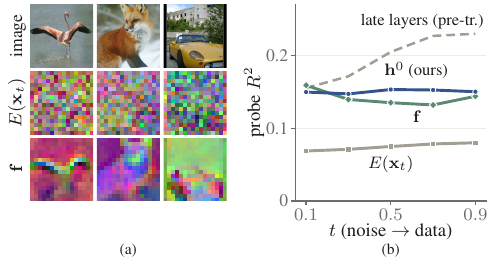}
\caption{\textbf{The injected features.} (a)~First three principal components (RGB) of the pre-trained model's input tokens and of $\vf$, for the same noisy input ($t{=}0.3$). (b)~Linear decodability ($R^2$) of clean-image DINOv2 features from the tokens vs.\ $t$ (\cref{app:analyses}).
}
\label{fig:z_pca}
\end{figure}

\paragraph{Semantics of the forwarded features.}
Our approach is motivated by the semantic information carried by late-layer features, which the model's input lacks.
We verify that the forwarded features $\vf$ bring this information to the input: their principal components outline the objects even when the noisy input shows no visible structure, and DINOv2~\cite{oquab2023dinov2} features of the clean image are about twice as linearly decodable from our model's input as from the pre-trained one (\cref{fig:z_pca}; details in \cref{app:analyses}).

\paragraph{Enhancing features.}
Since $\vf$ carries rich semantic information, and such information was shown to benefit the early layers of DiTs~\cite{yu2024representation, haghighi2026layersync}, we hypothesize that $\vf$ could improve generation even without the adapter $\varphi$ trained to process it.
To test this, we add $\vf$ to the token stream of the \emph{pre-trained} model, and find that the forwarded features alone dramatically improve image quality: they act as enhancing features for the pre-trained model.
To study this effect and disentangle the contributions of the adapter and the forwarded features, we introduce an \emph{adapter scale} (AS) $s$ that scales the low-rank update of every adapted layer (\cref{eq:lora}), replacing each frozen weight $W_\ell$ by
\begin{equation}
W_\ell + s\, B_\ell A_\ell,
\label{eq:as}
\end{equation}
so that $s{=}0$ recovers the pre-trained weights and $s{=}1$ the fine-tuned ones.

\paragraph{Effect of adapter scaling.}
We examine how $s$ affects the precision (quality) and recall (diversity) of the samples in the standard Inception feature space~\cite{kynkaanniemi2019improved}.
There, $s$ acts similarly to a CFG scale (\cref{fig:knobs}(a) vs.\ (c)): lowering it below 1 trades recall for precision, and raising it above 1 does the opposite.

It is tempting to conclude that adapter scaling is merely another form of guidance.
A closer look, however, reveals a different picture.
In the DINOv2 feature space, as suggested by \citet{stein2023exposing}, lowering $s$ still increases precision, but largely preserves and can even improve recall, whereas CFG reduces recall in both spaces (\cref{fig:knobs}); qualitatively, lowering $s$ typically sharpens the samples without a clear loss of diversity (\cref{fig:diversity}).
Its effect also changes with the fine-tuning stage and the sampling budget (\cref{fig:knobs_ckpts,fig:lownfe}).
Moreover, adapter scaling requires no additional network evaluations or training and does not extrapolate away from a weaker prediction.
We therefore argue that it is not a form of guidance, use it as an inference-time knob that can further improve results, and report results obtained with it as unguided; we discuss this further in \cref{app:knobs}.

After 1K fine-tuning iterations, scaling the adapter all the way to $s{=}0$, \ie using the pre-trained model with $\vf$ added to its input tokens, nearly matches the FID of the pre-trained model with CFG (\cref{tab:knobs_1k}, (c) vs.\ (d)).
We further discuss these enhancing features in \cref{sec:discussion}.

\subsection{Feature-Space CFG}
\label{sec:fsg}

\begin{figure}[t]
\centering
\includegraphics[width=\linewidth]{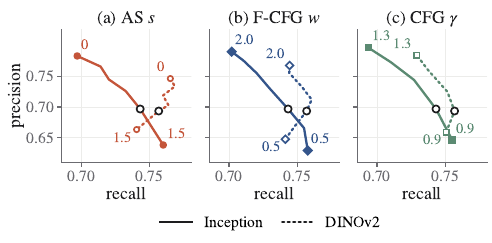}
\caption{\textbf{Inference-time knobs} on SiT-XL/2 after 1K fine-tuning iterations (50 Euler steps, 10K samples): precision vs.\ recall for (a)~AS, (b)~F-CFG and (c)~CFG; circle: the default setting ($s{=}w{=}\gamma{=}1$). Solid: Inception; dashed: DINOv2.
}
\label{fig:knobs}
\end{figure}

\begin{figure}[t]
\centering
\includegraphics[width=0.85\linewidth]{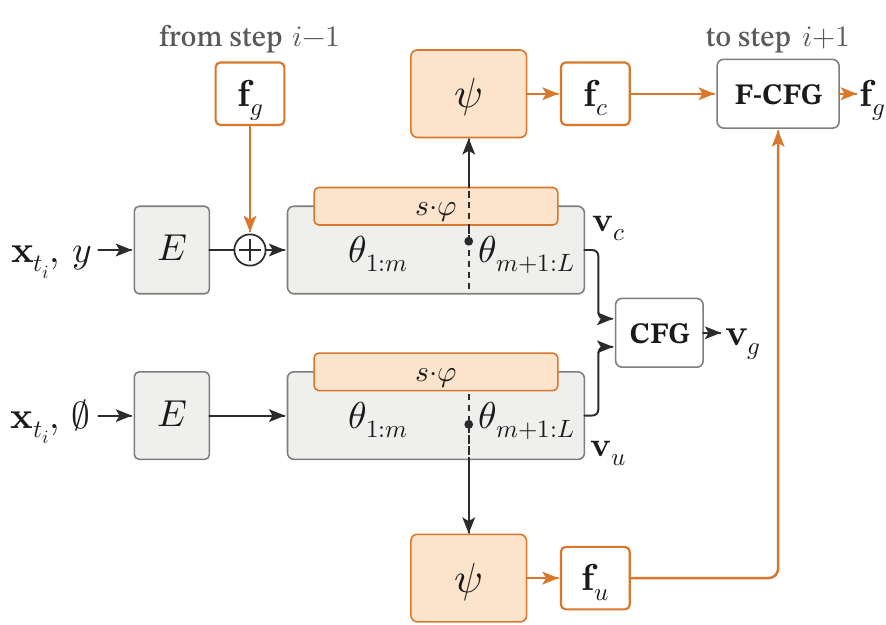}
\caption{\textbf{F-CFG and CFG} at sampling step $i$. An unconditional pass (null label $\varnothing$, no injected features) yields $\vf_u$ and $\vv_u$: F-CFG guides the features passed to the next step, and CFG guides the predicted velocity. Both are optional and can be combined, sharing the unconditional pass.
}
\label{fig:fsg}
\end{figure}

Our modifications radically improve the generative performance of the \emph{unguided} model.
These improvements can be further supplemented with guidance.
Besides standard CFG on the predicted velocity, which \method supports (\cref{tab:cfg-ours}), our approach also enables CFG in feature space.
We denote by $\vf_c$ the features produced by a network pass conditioned on $y$ (e.g., a class label or a text prompt), and propose to produce an additional set of features $\vf_u$ with an unconditional pass, using the null condition $\varnothing$ (\cref{fig:fsg}).
Analogously to CFG, we can amplify the condition-specific component of the features with a scale $w$,
\begin{equation}
\vf_g = \vf_u + w\cdot(\vf_c - \vf_u),
\end{equation}
and use these \emph{guided} features as the input to the next network evaluation.

Like CFG, this feature-space CFG (F-CFG) controls the precision--recall trade-off, improving image quality at the cost of diversity (\cref{fig:knobs}b).

\begin{wrapfigure}{r}{0.5\linewidth}
\vspace{-12pt}
\centering
\includegraphics[width=\linewidth]{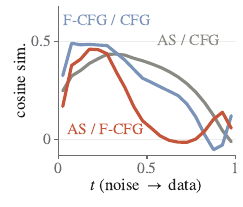}
\vspace{-16pt}
\caption{\raggedright Cosine similarity of the velocity corrections of AS, F-CFG and CFG vs.\ $t$ (\cref{app:knobs}).}
\label{fig:corr_cos}
\vspace{-10pt}
\end{wrapfigure}
F-CFG thus joins AS and standard CFG as inference-time knobs. The three impose different corrections in velocity space (\cref{fig:corr_cos}); in particular, the corrections of AS and F-CFG are nearly orthogonal in the second half of sampling.
This motivates combining them, which often yields the best results (\cref{tab:knobs_1k}, (f)).
We further discuss the inference-time knobs in \cref{app:knobs}.

%% file: sections/experiments.tex
\section{Experiments}
\label{sec:experiments}
Following prior work \cite{peebles2023scalable, ma2024sit, yu2024representation}, our main evaluation is class-conditional generation on ImageNet (\cref{sec:imagenet_exp}). We further evaluate on text-to-image generation (\cref{sec:t2i_exp}) and ablate our design choices (\cref{sec:ablation_exp}). Additional results, ablations and analyses are provided in the appendix.

\subsection{Class-Conditional Generation}
\label{sec:imagenet_exp}

\paragraph{Setup.}
We apply our fine-tuning to the released class-conditional ImageNet $256{\times}256$ \cite{deng2009imagenet} models of three standard baselines: DiT \cite{peebles2023scalable}, SiT \cite{ma2024sit}, and REPA \cite{yu2024representation}. All pre-trained weights stay frozen, and each model is fine-tuned for approximately two epochs with its original training recipe.
We follow the standard ADM evaluation \cite{dhariwal2021diffusion}: FID \cite{heusel2017gans}, precision and recall \cite{kynkaanniemi2019improved} in Inception \cite{szegedy2016rethinking} feature space, on 50k samples with uniformly random labels. As Inception-space metrics have known shortcomings \cite{kynkaanniemi2022role}, we also report the Fr\'echet distance, precision and recall in DINOv2 \cite{oquab2023dinov2} feature space, following the recommendation of \citet{stein2023exposing}.
Following \cite{ahn2026correction}, all methods use their own samplers at a matched budget of 250 NFE, counted in evaluations of the base network: the number of sampling steps is adjusted to account for any additional computation, such as the extra evaluations of CFG and of our projector.
The CFG baselines use the authors' guidance settings. For our model, we report the default unguided configuration, the result with AS where it improves FID, and the guided configuration with F-CFG. Full details are in \cref{app:implementation}.

\begin{figure}[t]
\centering
\includegraphics[width=\linewidth]{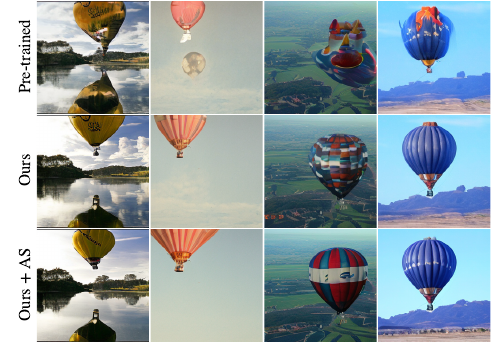}
\caption{\textbf{Our method preserves diversity.} Unguided SiT-XL/2 samples of ``balloon'' from four initial noises, shared across rows. Ours ($s{=}1$) repairs each pre-trained sample while keeping its layout, and AS (here, $s{=}0$) often further sharpens it. More examples in \cref{fig:diversity-full}.}
\label{fig:diversity}
\end{figure}

\paragraph{Main results.}
\Cref{tab:main} summarizes the results: \method dramatically improves the unguided performance of all three baselines.
Almost all metrics improve, in both Inception and DINOv2 feature space; the one exception is Inception recall, which decreases slightly, while DINOv2 recall increases. Qualitatively, we observe no loss of sample diversity (\cref{fig:diversity}). By slightly increasing the adapter scale, we can match or exceed the Inception recall of the pre-trained models while maintaining a substantial gain on all other metrics (\cref{tab:recall-matched}).
Notably, without any guidance, \method reaches a lower FID than the pre-trained models with CFG on SiT and REPA, and, with AS, on DiT as well.
F-CFG further improves FID on all three models, to 1.58 (DiT), 1.59 (SiT) and 1.30 (REPA). 

\begin{figure*}[t]
\centering
\includegraphics[width=\textwidth]{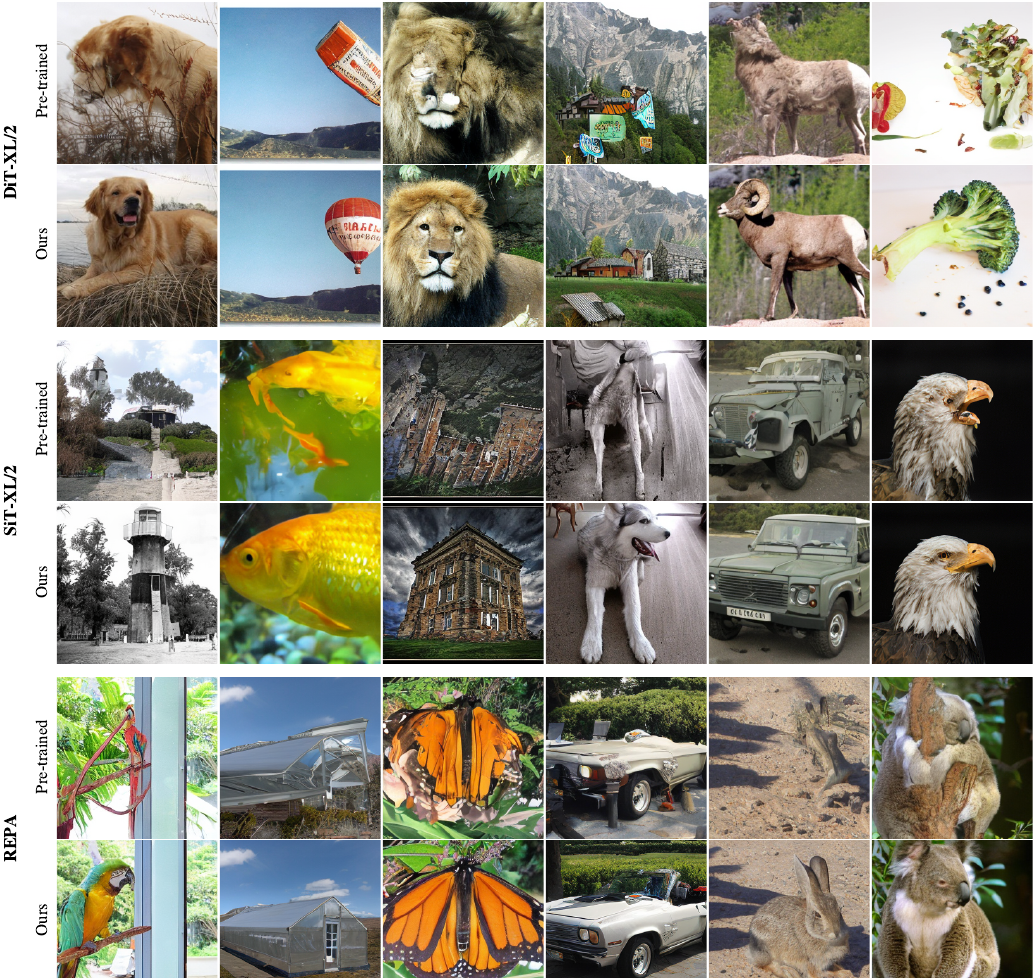}
\caption{\textbf{Qualitative comparison without guidance.} Samples of the pre-trained models and of our fine-tuned models ($s{=}1$), generated from the same initial noise (sampling details in \cref{app:qual}).}
\label{fig:qual-main}
\end{figure*}

\Cref{fig:qual-main} shows qualitative examples: from the same initial noise, \method corrects distorted objects and implausible structures in the pre-trained samples while largely keeping the overall layout and colors.

\paragraph{Higher resolution.}
The gains carry over to ImageNet $512{\times}512$ (\cref{tab:sit512}): without guidance, our fine-tuned SiT-XL/2 reduces FID from 9.69 to 3.04 (2.98 with AS) and FD$_\text{DINOv2}$ from 193.1 to 72.7 (69.4 with AS), close to the pre-trained model with CFG at a much higher recall. Qualitative examples are in \cref{fig:qual-512}.

\begin{figure}[t]
\centering
\includegraphics[width=\linewidth]{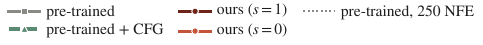}\\[2pt]
\begin{minipage}[t]{0.41\linewidth}
\centering
\includegraphics[width=\linewidth]{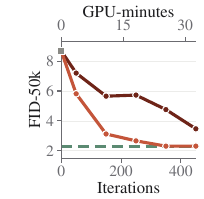}
\caption{\raggedright \textbf{Quick adaptation} of SiT-XL/2: unguided FID-50k vs.\ fine-tuning iterations. Top: GPU-minutes on one RTX PRO 6000.}
\label{fig:quick}
\end{minipage}\hfill
\begin{minipage}[t]{0.56\linewidth}
\centering
\includegraphics[width=\linewidth]{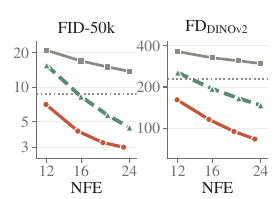}
\caption{\raggedright \textbf{Low-NFE sampling} on SiT-XL/2 (Euler, matched NFE; CFG $w{=}1.5$). Dotted: pre-trained, 250 NFE, no guidance.}
\label{fig:lownfe50k}
\end{minipage}
\end{figure}

\paragraph{Quick adaptation.}
While our main experiments fine-tune for a few epochs, \method yields large improvements even after only a few hundred iterations (\cref{fig:quick}). After just 50 iterations, about 4 minutes on a single RTX PRO 6000 GPU, FID on SiT-XL/2 drops from 8.67 to 7.20, and to 5.82 with AS. After 350 iterations, under half an hour, the model with AS matches the pre-trained model with CFG without any guidance, and after 450 iterations, even without AS, our model reaches less than half the FID of the pre-trained model (3.48). \method is thus practical even in resource-constrained settings.

\paragraph{Surpassing larger models with a single epoch.}
We apply our method to the smaller SiT-B/2 and SiT-L/2, fine-tuning each for a single epoch. The unguided FID-50k of SiT-B/2 improves from 28.23 to 16.48, and to 13.69 with AS, surpassing the pre-trained SiT-L/2, which has more than 2.5$\times$ as many parameters. SiT-L/2 improves from 13.94 to 6.96, and to 5.21 with AS, both surpassing the pre-trained SiT-XL/2 by a clear margin, although SiT-XL/2 is larger and was trained for much longer\footnote{According to the official SiT repository, SiT-B/2 and SiT-L/2 were trained for 800K iterations; SiT-XL/2 was trained for 7M~\cite{ma2024sit}.}. Our method can thus compensate for smaller, less trained models (\cref{fig:teaser}, right).
This connects \method to looped diffusion transformers~\cite{goyal2026elt, derakhshani2026lift, chng2026looped}, which match larger models by reapplying shared blocks within each denoising step; \method instead accumulates computation across sampling steps through its cross-step feature forwarding.

\paragraph{Low-NFE sampling.}
Weakening the adapter improves generation at low sampling budgets. %
With $s{=}0$, SiT-XL/2 at only 12 NFE already achieves a lower FID and FD$_\text{DINOv2}$ than the pre-trained model at the full budget of 250 NFE, and it outperforms the pre-trained model with CFG on both metrics throughout the low-NFE range (\cref{fig:lownfe50k}). All sampling budgets and adapter scales are compared in \cref{fig:lownfe}.

\definecolor{chaining}{gray}{0.92}
\providecommand{\rowcolor}[1]{}
\providecommand{\pub}[1]{{\color{gray}\scriptsize(#1)}}

\begin{table}[t]
\centering
\small
\setlength{\tabcolsep}{3.8pt}
\caption{\textbf{Class-conditional ImageNet $256{\times}256$} (50k samples, 250 NFE; settings in \cref{tab:sample-config}). Ours {\setlength{\fboxsep}{1pt}\colorbox{chaining}{shaded}}; best per base model in bold.}
\label{tab:main}
\begin{tabular}{l ccc ccc}
\toprule
& \multicolumn{3}{c}{Inception} & \multicolumn{3}{c}{DINOv2} \\
\cmidrule(lr){2-4} \cmidrule(l){5-7}
Method & FID$\downarrow$ & P$\uparrow$ & R$\uparrow$ & FD$\downarrow$ & P$\uparrow$ & R$\uparrow$ \\
\midrule
\multicolumn{7}{l}{\textit{DiT-XL/2 \cite{peebles2023scalable}}} \\
Pre-trained & 9.70 & 0.664 & \textbf{0.672} & 208.5 & 0.677 & 0.653 \\
\quad + CFG & 2.79 & \textbf{0.843} & 0.552 & 71.5 & \textbf{0.842} & 0.527 \\
\rowcolor{chaining} \method & 3.02 & 0.739 & 0.658 & 96.5 & 0.755 & 0.673 \\
\rowcolor{chaining} \quad + AS & 1.95 & 0.775 & 0.637 & 70.7 & 0.784 & \textbf{0.681} \\
\rowcolor{chaining} \quad + AS + F-CFG & \textbf{1.58} & 0.792 & 0.629 & \textbf{54.9} & 0.813 & 0.658 \\
\midrule
\multicolumn{7}{l}{\textit{SiT-XL/2~\cite{ma2024sit}}} \\
Pre-trained & 8.67 & 0.684 & \textbf{0.669} & 229.3 & 0.673 & 0.640 \\
\quad + CFG & 2.29 & \textbf{0.837} & 0.563 & 83.1 & \textbf{0.826} & 0.539 \\
\rowcolor{chaining} \method & 1.74 & 0.783 & 0.640 & 77.2 & 0.774 & \textbf{0.666} \\
\rowcolor{chaining} \quad + F-CFG & \textbf{1.59} & 0.789 & 0.635 & \textbf{69.0} & 0.790 & 0.663 \\
\midrule
\multicolumn{7}{l}{\textit{REPA \cite{yu2024representation}}} \\
Pre-trained & 6.00 & 0.702 & \textbf{0.682} & 147.0 & 0.718 & 0.694 \\
\quad + CFG & 1.45 & \textbf{0.794} & 0.645 & 58.9 & \textbf{0.834} & 0.646 \\
\rowcolor{chaining} \method & 1.36 & 0.785 & 0.653 & 41.0 & 0.829 & \textbf{0.702} \\
\rowcolor{chaining} \quad + F-CFG & \textbf{1.30} & 0.785 & 0.657 & \textbf{39.7} & 0.831 & 0.696 \\
\bottomrule
\end{tabular}

\end{table}

\begin{table}[t]
\centering
\small
\setlength{\tabcolsep}{3.8pt}
\caption{\textbf{Class-conditional ImageNet $512{\times}512$} (50k samples, 250 NFE; settings in \cref{tab:sample-config}). Ours {\setlength{\fboxsep}{1pt}\colorbox{chaining}{shaded}}; best in bold.}
\label{tab:sit512}
\begin{tabular}{l ccc ccc}
\toprule
& \multicolumn{3}{c}{Inception} & \multicolumn{3}{c}{DINOv2} \\
\cmidrule(lr){2-4} \cmidrule(l){5-7}
Method & FID$\downarrow$ & P$\uparrow$ & R$\uparrow$ & FD$\downarrow$ & P$\uparrow$ & R$\uparrow$ \\
\midrule
\multicolumn{7}{l}{\textit{SiT-XL/2}} \\
Pre-trained & 9.69 & 0.763 & \textbf{0.637} & 193.1 & \textbf{0.952} & 0.704 \\
\quad + CFG & \textbf{2.94} & \textbf{0.844} & 0.516 & 70.9 & 0.933 & 0.545 \\
\rowcolor{chaining} \method & 3.04 & 0.807 & 0.609 & 72.7 & 0.941 & \textbf{0.712} \\
\rowcolor{chaining} \quad + AS\phantom{ + F-CFG} & 2.98 & 0.812 & 0.606 & \textbf{69.4} & 0.941 & 0.707 \\
\bottomrule
\end{tabular}
\end{table}

\subsection{Text-to-Image Generation}
\label{sec:t2i_exp}

We further evaluate \method on text-to-image generation. Following prior work \cite{yu2024representation, jiang2025no}, we train an MMDiT \cite{esser2024scaling} on COCO-2014 \cite{lin2014microsoft} for 150K iterations, and then apply our fine-tuning for only 1.5K additional iterations.
In \cref{tab:t2i} we report FID and FD$_\text{DINOv2}$ on 30K samples (Euler, 250 NFE; details in \cref{app:implementation}):
\method substantially improves generation without guidance, more than halving the FID of the pre-trained model with AS (15.91 to 7.30). With CFG, \method also outperforms the guided pre-trained model (5.12 \vs 5.95). Qualitative examples are in \cref{fig:t2i-qual}.

\begin{table}[t]
\centering
\small
\caption{\textbf{Text-to-image} on COCO $256{\times}256$ with MMDiT.}
\label{tab:t2i}
\begin{tabular}{l cc}
\toprule
Method & FID-30k$\downarrow$ & FD$_{\text{DINOv2}}\downarrow$ \\
\midrule
Pre-trained & 15.91 & 688.3 \\
\quad + CFG & 5.95 & 402.9 \\
\rowcolor{chaining} \method & 9.11 & 514.0 \\
\rowcolor{chaining} \quad + AS & 7.30 & 425.4 \\
\rowcolor{chaining} \quad + CFG & \textbf{5.12} & \textbf{333.5} \\
\bottomrule
\end{tabular}
\end{table}

\subsection{Ablations}
\label{sec:ablation_exp}

We ablate our design choices by fine-tuning the pre-trained SiT-B/2 for one epoch and reporting FID and FD$_\text{DINOv2}$ on 10k generated samples, without guidance (\cref{tab:ablation}). Further ablations are in \cref{app:ablations}.

\paragraph{Training the projector blocks.}
Freezing the projector's blocks, so that $\vf$ is simply a learned linear projection of the output of the pre-trained final blocks, performs worse (\cref{tab:ablation}, frozen projector blocks).

\paragraph{Feature forwarding.}
Fine-tuning the LoRA adapters for one epoch without the forwarded features slightly degrades performance relative to the pre-trained model (\cref{tab:ablation}, w/o features), possibly because we sample with the raw adapter weights, without EMA, unlike the pre-trained model. Added capacity and training thus do not explain the improvement.

\paragraph{Adding an adapter to process $\vf$.}
Training only the projector $\psi$ and omitting the adapter $\varphi$, i.e., learning features that the frozen pre-trained model can use, improves substantially over the pre-trained model but remains far from our full method (\cref{tab:ablation}, w/o adapter).

\paragraph{Communicating in feature space.}
Feeding the previous step's clean-sample estimate $\hat{x}_1$ instead of $\vf$, similarly to~\cite{chen2022analog}, improves performance over the pre-trained model but remains far behind our feature forwarding (\cref{tab:ablation}, sample-space self-conditioning), indicating that bypassing the sample-space bottleneck is key to our gains.

\begin{table}[t]
\centering
\footnotesize
\caption{\textbf{Ablations} on SiT-B/2 (10k samples, 250 NFE).}
\label{tab:ablation}
\begin{tabular}{@{}lcc@{}}
\toprule
Variant & FID-10k$\downarrow$ & FD$_\text{DINOv2}\downarrow$ \\
\midrule
Pre-trained & 30.74 & 667.2 \\
\method & \textbf{19.29} & \textbf{495.2} \\
\quad frozen projector blocks & 21.22 & 522.3 \\
\quad w/o features & 31.75 & 684.1 \\
\quad w/o adapter & 26.29 & 594.9 \\
\quad sample-space self-conditioning & 27.24 & 618.0 \\
\bottomrule
\end{tabular}
\end{table}

%% file: sections/discussion.tex
\section{Discussion and Future Work}
\label{sec:discussion}

\begin{figure}[t]
\centering
\begin{minipage}[t]{0.485\linewidth}\centering
\includegraphics[width=\linewidth]{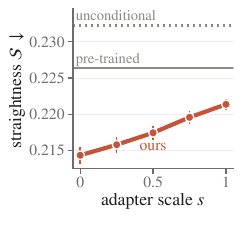}
\caption{\raggedright \textbf{Straightness} $\mathcal{S}$ (lower: straighter) vs.\ adapter scale $s$.}
\label{fig:straightness}
\end{minipage}\hfill
\begin{minipage}[t]{0.485\linewidth}\centering
\includegraphics[width=\linewidth]{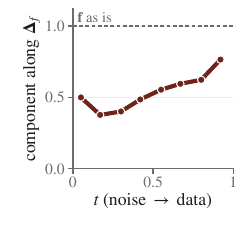}
\caption{\raggedright \textbf{Cancellation}: velocity change along $\vDelta_f$, in units of $\|\vDelta_f\|$, vs.\ noise level.}
\label{fig:cancellation}
\end{minipage}
\end{figure}

We have introduced \method, a simple and general method that substantially improves the performance of pre-trained DiTs by forwarding late-layer features across sampling steps, requiring only a brief fine-tuning stage.
Beyond these gains, adapter scaling (\cref{sec:adapter_scaling}) reveals a surprising phenomenon: although the model is trained with the adapter fully active ($s{=}1$), lowering $s$ at inference can improve image quality (\cref{fig:knobs}).
Most strikingly, turning off the learned adapter $\varphi$ completely ($s{=}0$), thus restoring the pre-trained backbone weights, performs far better than the pre-trained model---even with only about 5\% of its sampling budget (\cref{fig:lownfe50k})---although the two differ only in the features $\vf$ added to the input tokens.
In certain settings, namely early in fine-tuning and at low sampling budgets, it even outperforms the full fine-tuned model (\cref{fig:lownfe,fig:knobs_ckpts}).
To investigate the role of these enhancing features in the gains, we examine how they affect sampling trajectories, how the adapter modifies their influence, and whether they are unique; details of all analyses are in \cref{app:analyses}.

\paragraph{Straighter sampling trajectories.}
Feature forwarding provides each denoising step with features derived from the late-layer representations computed at the previous step.
We hypothesize that these features help stabilize the model's output across steps, reducing changes in denoising direction and yielding straighter sampling trajectories.
To examine this, we measure the trajectory straightness $\mathcal{S}$~\cite{liu2022flow}, which quantifies how much the sampling trajectory deviates from a straight path.
Our base model ($s{=}1$) indeed samples along straighter trajectories than the pre-trained model, by a margin comparable to the difference between the pre-trained model's unconditional and conditional sampling (\cref{fig:straightness}).

\paragraph{The adapter partially cancels the effect of $\vf$.}
We measure how much of the enhancing features' effect on the pre-trained network, $\vDelta_f = \vv_\theta(\vx_t; \vf) - \vv_\theta(\vx_t)$, remains in the fine-tuned model, by projecting its total change, $\vv_{\theta,\varphi}(\vx_t; \vf) - \vv_\theta(\vx_t)$, onto $\vDelta_f$. In the noisier half of sampling, this projection is at most half of $\vDelta_f$ (\cref{fig:cancellation}): the adapter partially counteracts the effect of the forwarded features.
This  suggests that lowering $s$ restores more of the features' stabilizing effect: trajectories become straighter as $s$ decreases, with the straightest at $s{=}0$ (\cref{fig:straightness}), while the part retained at $s{=}1$ still suffices for trajectories straighter than the pre-trained model's.
Since straighter trajectories reduce discretization errors, this may also explain the strong low-NFE performance of lower adapter scales (\cref{fig:lownfe}).

\paragraph{Different enhancing features exist.}\label{par:diff_features}
To test whether the enhancing features---which substantially improve the pre-trained model---are unique, we fine-tune SiT-B/2 for 500 iterations from four random initializations.
All four yield similar gains at $s{=}0$ (FID-10k about 19, vs.\ 31.7 for the pre-trained model), although the obtained features differ substantially (mean per-token cosine similarity of about $0.3$).
This suggests that many different enhancing features exist; our approach obtains them as a by-product of end-to-end fine-tuning of the projector and adapter with the standard denoising loss.

\paragraph{Future directions.}
Our empirical findings shed some light on the effect of enhancing features.
We believe they open avenues for a deeper theoretical understanding of the interaction between forwarded features and learned adaptations, and motivate exploring other ways of finding enhancing features, complementing the rich literature on velocity-space corrections such as CFG.

%% file: sections/conclusion.tex
\section*{Acknowledgments}
Or Litany acknowledges support from the Israel Science Foundation (grant 624/25) and the Azrieli Foundation Early Career Faculty Fellowship. The authors gratefully acknowledge this support. This research was supported by the Council for Higher Education in Israel under the Moonshot Project.

%% file: sections/appendix.tex
\startcontents[appendixtoc]
\onecolumn   %
\printcontents[appendixtoc]{}{1}{\section*{Appendix Contents}\setcounter{tocdepth}{2}}
\twocolumn

\section{Implementation Details}
\label{app:implementation}

\paragraph{Fine-tuning.}
We fine-tune each released model with its own training recipe, so that our architectural change (\cref{sec:method}) is the only difference from the original training. Specifically, for REPA, we keep its representation-alignment loss (coefficient 0.5).

The pre-trained weights remain frozen; we train only the projector $\psi$ and rank-32 LoRA adapters $\varphi$ ($\alpha{=}r$) on the attention (qkv and output) and MLP linear layers of every block. The adapters are active in both passes of a training step, including the gradient-free first pass that computes $\vh^m$ (\cref{fig:method}). As in standard classifier-free guidance training, 10\% of the class labels (captions for text-to-image) are dropped; these samples receive a zero feature input, so their first pass can be skipped, matching the unconditional pass used by CFG and F-CFG at sampling (\cref{fig:fsg}).

On ImageNet, we fine-tune for up to three epochs, save a checkpoint every 256K training images, and report a checkpoint selected by FID-10k. We evaluate the raw fine-tuned weights rather than their exponential moving average (EMA); as a result, FID is not strictly monotonic between consecutive checkpoints.
Full training settings are listed in \cref{tab:train-config}.

\paragraph{Projector.}
The projector $\psi$ consists of $K$ transformer blocks, initialized as a copy of the last $K$ blocks of the pre-trained model, followed by a parameter-free LayerNorm \cite{ba2016layer} and a bias-free $d{\times}d$ linear projection.
The copied blocks keep their timestep and condition modulation and are trained in full, whereas the final projection is initialized to zero, so that $\vf{=}0$ at the start of fine-tuning and the fine-tuned model initially coincides with the pre-trained one.

We read the features after block $m = L - K$, so that computing $\vf$ costs $L$ blocks, the same as one standard forward pass.
We choose $K$ so that the projector spans 20--25\% of the network depth (\cref{tab:train-config}), a choice supported by the projector-depth ablation in \cref{app:ablations}.

\paragraph{Sampling.}
Each model is sampled with the sampler used in its original paper. Following \citet{ahn2026correction}, all methods in our main experiments are compared at a matched budget of 250 NFE, counted in forward passes of the base network (\cref{tab:sample-config}).

Our models use a single-pass sampler (\cref{fig:method}(b)), which costs $L{+}K$ blocks per step; in the first step, where no features from a previous step exist, the features are computed by an additional first pass, as in training, so that this step costs $2L{+}K$ blocks.

In the main experiments, F-CFG is applied only on an interval of the trajectory, outside of which the unconditional pass is skipped.
We account for the additional compute of the projector, F-CFG, and CFG (for the baselines) by adjusting the number of sampling steps: \eg, our XL models use 205 steps instead of 250, and 146 with F-CFG (\cref{tab:sample-config}).

The adapter scale $s$ and the guidance scales are selected by FID on 10K samples.

\paragraph{Other experiments.}
\begin{itemize}
\item \emph{ImageNet $512{\times}512$}: we fine-tune the released SiT-XL/2 $512{\times}512$ checkpoint with the SiT-XL/2 recipe (\cref{tab:train-config}) for 10K iterations; all methods use the SiT-XL/2 sampling settings, and AS uses $s{=}0.95$, selected by FID on 5K samples.
\item \emph{Text-to-image}: following U-ViT~\cite{bao2023all} and REPA~\cite{yu2024representation}, we generate 30K samples from captions of the COCO-2014 validation set (one randomly chosen caption per image) and compute FID with the ADM evaluator and FD$_\text{DINOv2}$ against the validation images; sampling settings are in \cref{tab:sample-config}.
\item \emph{Model scale} (\cref{fig:teaser}, right): SiT-B/2 and SiT-L/2 are sampled like SiT-XL/2 at 250 NFE (199 steps for our models), with AS at $s{=}0.2$ and $s{=}0.5$, respectively.
\item \emph{Quick adaptation} (\cref{fig:quick}): checkpoints are sampled exactly as our main SiT-XL/2 model.
\item \emph{Low NFE} (\cref{fig:lownfe50k}): all models use deterministic Euler sampling, and ours uses $s{=}0$; as in the main experiments, we adjust the number of steps of our model and of CFG (baseline setting of $w{=}1.5$ \cite{ma2024sit}) to match the NFE budgets.
\end{itemize}

\paragraph{Baselines.}
We evaluate all baselines from their released checkpoints and samplers, under the same protocol as our models. For CFG, we follow the guidance protocol stated in each paper, adjusting only the number of steps to the matched budget. For completeness, \cref{tab:imagenet256-random} also lists the numbers reported by the authors.

We compare with the concurrent Correction Training~\cite{ahn2026correction} separately in \cref{app:correction}, re-evaluating its released checkpoints with our evaluation pipeline.

\paragraph{Compute.}
Fine-tuning SiT-XL/2 for 10K iterations takes about three hours on 4 RTX PRO 6000 GPUs.

All reported FID-50k results are computed on RTX PRO 6000 GPUs. Some FID-10k experiments ran on L40S GPUs; FID differs slightly between GPU families for the same samples, which explains, \eg, the two pre-trained SiT-B/2 values in the paper (30.74 and 31.7), but each experiment uses a single GPU family throughout.

\begin{table*}[t]
\centering
\footnotesize
\setlength{\tabcolsep}{5pt}
\caption{\textbf{Training settings.} Optimizer: AdamW without weight decay, constant learning rate.}
\label{tab:train-config}
\begin{tabular}{l cccc}
\toprule
& DiT-XL/2 & SiT-XL/2 & REPA (SiT-XL/2) & MMDiT (T2I) \\
\midrule
\multicolumn{5}{l}{\textit{Pre-trained model}} \\
Checkpoint & released & released & released & ours \\
Parameters & 675M & 675M & 675M & 505M \\
Depth $L$ & 28 & 28 & 28 & 24 \\
Data & \multicolumn{3}{c}{ImageNet $256{\times}256$} & COCO 2014 train \\
Space & SD-VAE latents & SD-VAE latents & SD-VAE latents & SD-VAE latents \\
Objective & $\epsilon$-pred.\ + learned $\Sigma$ & $v$-pred. & $v$-pred.\ + REPA & $v$-pred. \\
Iterations & 7M & 7M & 4M & 150k \\
Epochs & 1400 & 1400 & 800 & 464 \\
\midrule
\multicolumn{5}{l}{\textit{Our fine-tuning}} \\
Projector depth $K$ & 6 & 6 & 6 & 6 \\
Trainable params & 161M & 161M & 161M & 139M \\
Iterations & 8k & 10k & 12k & 1.5k \\
Epochs & 1.6 & 2.0 & 2.4 & 4.6 \\
Batch size & 256 & 256 & 256 & 256 \\
$(\beta_1, \beta_2)$ & (0.9, 0.999) & (0.9, 0.999) & (0.9, 0.999) & (0.9, 0.999) \\
Learning rate & $10^{-4}$ & $10^{-4}$ & $10^{-4}$ & $10^{-4}$ \\
Grad.\ clipping & -- & -- & 1.0 & 1.0 \\
\bottomrule
\end{tabular}
\end{table*}

\begin{table}[t]
\centering
\footnotesize
\setlength{\tabcolsep}{3.5pt}
\caption{\textbf{Sampling settings} of \cref{tab:main,tab:t2i}, all at 250 NFE. NFE counts network evaluations in units of one forward pass of the base model. For the pre-trained baselines, CFG follows the scale and interval reported in each paper; for MMDiT, the CFG scale is selected by FID. Intervals: $t{=}1$ is data (DiT: $\bar{\alpha}_t$).}
\label{tab:sample-config}
\begin{tabular}{l ccc cc}
\toprule
& & & & \multicolumn{2}{c}{Guidance} \\
\cmidrule(l){5-6}
Method & Steps & NFE & $s$ & Scale $w$ & Interval \\
\midrule
\multicolumn{6}{l}{\textit{DiT-XL/2; DDPM ancestral sampling}} \\
Pre-trained & 250 & 250 & -- & -- & -- \\
\quad + CFG & 125 & 250 & -- & 1.5 & all $t$ \\
\method & 205 & 250 & 1 & -- & -- \\
\quad + AS & 205 & 250 & 0.75 & -- & -- \\
\quad + AS + F-CFG & 168 & 250 & 0.65 & 2.6 & $\bar{\alpha}_t \ge 0.5$ \\
\midrule
\multicolumn{6}{l}{\textit{SiT-XL/2; Euler--Maruyama SDE}} \\
Pre-trained & 250 & 250 & -- & -- & -- \\
\quad + CFG & 125 & 250 & -- & 1.5 & all $t$ \\
\method & 205 & 250 & 1 & -- & -- \\
\quad + F-CFG & 146 & 249 & 1 & 1.6 & $t \ge 0.5$ \\
\midrule
\multicolumn{6}{l}{\textit{REPA (SiT-XL/2); Euler--Maruyama SDE}} \\
Pre-trained & 250 & 250 & -- & -- & -- \\
\quad + CFG & 148 & 250 & -- & 1.8 & $t \ge 0.3$ \\
\method & 205 & 250 & 1 & -- & -- \\
\quad + F-CFG & 146 & 249 & 1 & 1.6 & $t \ge 0.5$ \\
\midrule
\multicolumn{6}{l}{\textit{MMDiT (text-to-image); Euler ODE}} \\
Pre-trained & 250 & 250 & -- & -- & -- \\
\quad + CFG & 125 & 250 & -- & 2.9 & all $t$ \\
\method & 199 & 250 & 1 & -- & -- \\
\quad + AS & 199 & 250 & 0.2 & -- & -- \\
\quad + CFG & 110 & 249 & 1 & 3.0 & all $t$ \\
\bottomrule
\end{tabular}
\end{table}

\section{Additional Results}
\label{app:results}

This section reports additional quantitative results; additional qualitative results, for both class-conditional and text-to-image generation, are in \cref{app:qual}.

\subsection{Comparison with Reported Results}
\label{app:sota}

While our main experiments re-evaluate all baselines under a shared protocol (\cref{app:implementation}), for completeness we also compare with results reported in the literature on ImageNet $256{\times}256$, evaluated with the ADM evaluator on uniformly sampled class labels (\cref{tab:imagenet256-random}); note that these use each method's own sampler and budget.

Without guidance, \method far surpasses all methods in the same latent space on every backbone, and our REPA variant (FID 1.36) also outperforms all methods built on other VAEs and latent spaces. With guidance, our REPA variant (1.30) achieves the best result among methods using the same latent space.

Some methods instead report results with class-balanced sampling, \ie, exactly 50 samples for each of the 1000 classes, which typically lowers FID by about 0.1 \cite{zheng2026diffusion} (for our REPA variant, from 1.36 to 1.26). We therefore also evaluate our REPA variant under this protocol and compare with these results in \cref{tab:imagenet256-balanced}; without guidance, it again achieves the best FID.
All other numbers are as reported by their authors under the respective protocol; our models use 250 NFE with the settings of \cref{tab:sample-config}.

\begin{table*}[t]
\centering
\footnotesize
\setlength{\tabcolsep}{5pt}
\caption{\textbf{ImageNet $256{\times}256$, uniformly sampled class labels} (50K samples; FID / IS / precision / recall from the ADM evaluator). Other methods: numbers reported by their authors under this protocol. Ours (shaded): fine-tuned models at 250 NFE; guidance = F-CFG (with AS for DiT).}
\label{tab:imagenet256-random}
\begin{tabular}{>{\raggedright\arraybackslash}p{3.6cm} cccc cccc}
\toprule
& \multicolumn{4}{c}{w/o guidance} & \multicolumn{4}{c}{w/ guidance} \\
\cmidrule(lr){2-5} \cmidrule(lr){6-9}
Method & FID$\downarrow$ & IS$\uparrow$ & P$\uparrow$ & R$\uparrow$ & FID$\downarrow$ & IS$\uparrow$ & P$\uparrow$ & R$\uparrow$ \\
\midrule
\multicolumn{9}{l}{\textit{Pixel diffusion}} \\
ADM~\cite{dhariwal2021diffusion} & 10.94 & 101.0 & 0.69 & 0.63 & 3.94 & 215.8 & 0.83 & 0.53 \\
RIN~\cite{jabri2022scalable} & 3.42 & 182.0 & -- & -- & -- & -- & -- & -- \\
RDM~\cite{teng2024relay} & 5.27 & 153.4 & 0.75 & 0.62 & 1.99 & 260.5 & 0.81 & 0.58 \\
SiD2~\cite{hoogeboom2025simpler} & -- & -- & -- & -- & 1.38 & -- & -- & -- \\
\midrule
\multicolumn{9}{l}{\textit{Latent diffusion with SD-VAE}} \\
U-ViT-H/2~\cite{bao2023all} & 6.58 & -- & -- & -- & 2.29 & 263.9 & 0.82 & 0.57 \\
ViT-XL/2 (Min-SNR)~\cite{hang2023efficient} & 8.10 & -- & -- & -- & 2.06 & -- & -- & -- \\
MaskDiT~\cite{zheng2023fast} & 5.69 & 178.0 & 0.74 & 0.60 & 2.28 & 276.6 & 0.80 & 0.61 \\
MDTv2-XL/2~\cite{gao2023mdtv2} & -- & -- & -- & -- & 1.58 & 314.7 & 0.79 & 0.65 \\
FlowDCN-XL/2~\cite{wang2024exploring} & 8.36 & 122.5 & 0.69 & 0.65 & 2.00 & 263.2 & 0.82 & 0.58 \\
DiT-XL/2~\cite{peebles2023scalable} & 9.62 & 121.5 & 0.67 & 0.67 & 2.27 & 278.2 & 0.83 & 0.57 \\
\rowcolor{chaining}\quad + \method & 3.02 & 186.4 & 0.74 & 0.66 & -- & -- & -- & -- \\
\rowcolor{chaining}\quad + \method, AS & 1.95 & 211.1 & 0.78 & 0.64 & 1.58 & 243.3 & 0.79 & 0.63 \\
SiT-XL/2~\cite{ma2024sit} & 8.26 & 131.7 & 0.68 & 0.67 & 2.06 & 277.5 & 0.83 & 0.59 \\
\rowcolor{chaining}\quad + \method & 1.74 & 229.8 & 0.78 & 0.64 & 1.59 & 244.4 & 0.79 & 0.64 \\
REPA~\cite{yu2024representation} & 5.9 & 157.8 & 0.70 & 0.69 & 1.42 & 305.7 & 0.80 & 0.65 \\
\rowcolor{chaining}\quad + \method & \textbf{1.36} & 261.9 & 0.79 & 0.65 & 1.30 & 266.5 & 0.79 & 0.66 \\
\midrule
\multicolumn{9}{l}{\textit{Latent diffusion with other VAEs}} \\
CausalFusion-XL~\cite{deng2024causal} & 3.61 & 180.9 & 0.75 & 0.66 & 1.77 & 282.3 & 0.82 & 0.61 \\
LightningDiT-XL/2~\cite{yao2025reconstruction} & 2.17 & 205.6 & 0.77 & 0.65 & 1.35 & 295.3 & 0.79 & 0.65 \\
\midrule
\multicolumn{9}{l}{\textit{Latent diffusion with RAE}} \\
DiT$^\text{DH}$-XL~\cite{zheng2026diffusion} & 1.60 & 242.7 & -- & -- & \textbf{1.28} & 262.9 & -- & -- \\
\bottomrule
\end{tabular}
\end{table*}

\begin{table*}[t]
\centering
\footnotesize
\setlength{\tabcolsep}{5pt}
\caption{\textbf{ImageNet $256{\times}256$, class-balanced sampling} (50 images per class). Other methods: numbers reported by their authors under this protocol. Ours: as in \cref{tab:imagenet256-random}, with class-balanced labels.}
\label{tab:imagenet256-balanced}
\begin{tabular}{>{\raggedright\arraybackslash}p{3.6cm} cccc cccc}
\toprule
& \multicolumn{4}{c}{w/o guidance} & \multicolumn{4}{c}{w/ guidance} \\
\cmidrule(lr){2-5} \cmidrule(lr){6-9}
Method & FID$\downarrow$ & IS$\uparrow$ & P$\uparrow$ & R$\uparrow$ & FID$\downarrow$ & IS$\uparrow$ & P$\uparrow$ & R$\uparrow$ \\
\midrule
\multicolumn{9}{l}{\textit{Autoregressive}} \\
VAR~\cite{tian2024visual} & -- & -- & -- & -- & 1.92 & 323.1 & 0.82 & 0.59 \\
MAR~\cite{li2024autoregressive} & 2.35 & 227.8 & 0.79 & 0.62 & 1.55 & 303.7 & 0.81 & 0.62 \\
xAR-H~\cite{ren2025beyond} & -- & -- & -- & -- & 1.24 & 301.6 & 0.83 & 0.64 \\
\midrule
\multicolumn{9}{l}{\textit{Pixel diffusion}} \\
JiT-G/16~\cite{li2026back} & -- & -- & -- & -- & 1.82 & 292.6 & 0.79 & 0.62 \\
\midrule
\multicolumn{9}{l}{\textit{Latent diffusion with SD-VAE}} \\
DDT~\cite{wang2026ddt} & 6.27 & 154.7 & 0.68 & 0.69 & 1.26 & 310.6 & 0.79 & 0.65 \\
\rowcolor{chaining} REPA + \method & \textbf{1.26} & 262.5 & 0.79 & 0.65 & 1.20 & 269.0 & 0.79 & 0.66 \\
\midrule
\multicolumn{9}{l}{\textit{Latent diffusion with other VAEs}} \\
REPA-E~\cite{leng2025repa} & 1.69 & 219.3 & 0.77 & 0.67 & \textbf{1.12} & 302.9 & 0.79 & 0.66 \\
\midrule
\multicolumn{9}{l}{\textit{Latent diffusion with RAE}} \\
DiT$^\text{DH}$-XL~\cite{zheng2026diffusion} & 1.51 & 242.9 & 0.79 & 0.63 & 1.13 & 262.6 & 0.78 & 0.67 \\
\bottomrule
\end{tabular}
\end{table*}

\subsection{Unconditional Generation}
\label{app:uncond}
Our method does not depend on class conditioning. We fine-tune SiT-XL/2 for one epoch with the recipe of \cref{tab:train-config}, replacing every class label with the null label while still forwarding the features to the second pass, and sample with the null label. As a control, we fine-tune the same LoRA adapters with the same recipe but without forwarded features, \ie, standard LoRA fine-tuning. The control does not improve over the pre-trained model, whereas our model substantially reduces both FID and FD$_\text{DINOv2}$ (\cref{tab:uncond}).

\begin{table}[!ht]
\centering
\footnotesize
\setlength{\tabcolsep}{4pt}
\caption{\textbf{Unconditional generation} with SiT-XL/2 on ImageNet $256{\times}256$ (one epoch of fine-tuning with the null label, FID-50k, 250 NFE, $s{=}1$). Control: standard LoRA fine-tuning with the same recipe, without forwarded features. Best in bold.}
\label{tab:uncond}
\begin{tabular}{l ccc ccc}
\toprule
& \multicolumn{3}{c}{Inception} & \multicolumn{3}{c}{DINOv2} \\
\cmidrule(lr){2-4} \cmidrule(l){5-7}
Method & FID$\downarrow$ & P$\uparrow$ & R$\uparrow$ & FD$\downarrow$ & P$\uparrow$ & R$\uparrow$ \\
\midrule
Pre-trained & 43.01 & 0.508 & 0.630 & 587.6 & 0.559 & 0.460 \\
Control (standard FT) & 44.07 & 0.488 & \textbf{0.634} & 602.8 & \textbf{0.567} & 0.472 \\
\rowcolor{chaining} \method & \textbf{26.89} & \textbf{0.623} & 0.588 & \textbf{378.6} & 0.510 & \textbf{0.627} \\
\bottomrule
\end{tabular}
\end{table}

\section{Additional Ablations}
\label{app:ablations}
All ablations follow the setting of \cref{sec:ablation_exp}: SiT-B/2 ($L{=}12$) fine-tuned for one epoch, reporting FID and FD$_\text{DINOv2}$ on 10k samples without guidance (250 NFE). Unless varied, the base configuration uses a projector with $K{=}3$ blocks, reads the features after block $m{=}L{-}K{=}9$, and adds them to the input tokens.

\subsection{Projector}
\label{app:abl_projector}
\paragraph{Capacity-matched baseline.}
Our model adds trainable parameters (the projector and the adapter) and computation ($K$ blocks per step). To test whether these, rather than the forwarded features, explain the performance gain, we train a baseline with the same number of parameters and compute per sampling step, which adds the projector's output $\psi(\vh^m)$ to the final hidden state of the same network pass, just before the final layer, instead of forwarding it to the next step. This baseline does not improve over the pre-trained model, whereas forwarding the same features to the next step reduces FID substantially (\cref{tab:capacity}). The gain therefore stems from feature forwarding rather than from the added capacity.

\begin{table}[t]
\centering
\footnotesize
\setlength{\tabcolsep}{4pt}
\caption{\textbf{Capacity-matched baseline} on SiT-B/2 (one epoch of fine-tuning, FID-10k, 250 NFE, $s{=}1$): the projector's output added to the same pass instead of forwarded to the next step, with the same number of parameters and compute per sampling step.}
\label{tab:capacity}
\begin{tabular}{l cc}
\toprule
Variant & FID$\downarrow$ & FD$_\text{DINOv2}\downarrow$ \\
\midrule
Pre-trained & 30.74 & 667.2 \\
Capacity-matched & 32.61 & 685.9 \\
\rowcolor{chaining} \method & \textbf{19.29} & \textbf{495.2} \\
\bottomrule
\end{tabular}
\end{table}

\paragraph{Projector depth.}
With the source and destination layers fixed, we vary the depth $K$ of the projector $\psi$ (\cref{sec:token_space}). Performance degrades for $K{<}3$, down to $K{=}0$, where the projector reduces to its LayerNorm and final linear projection, without any transformer blocks (\cref{fig:ablation}(c)). For $K{=}4$, the features are read after block 8 rather than 9, so that computing $\vf$ still costs $L$ blocks (as discussed in \cref{app:implementation}), and performance also degrades.

\subsection{Forwarded-Feature Placement}
\label{app:abl_placement}
\begin{figure}[!ht]
\centering
\includegraphics[width=\linewidth]{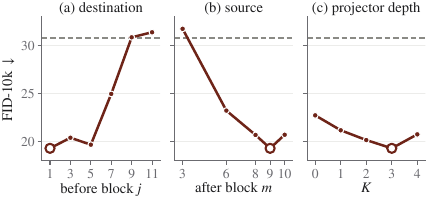}
\caption{\textbf{Ablations} on SiT-B/2. Open marker: our default model; dashed: the pre-trained model.}
\label{fig:ablation}
\end{figure}

\paragraph{Feature destination layer.}
Instead of adding $\vf$ before the first block, we add it to the residual stream before block $j > 1$. Performance is similar when injecting into early layers, but degrades sharply when injecting into middle or late layers (\cref{fig:ablation}(a)).

\paragraph{Feature source layer.}
With the projector depth fixed ($K{=}3$), features read from earlier blocks help considerably less (\cref{fig:ablation}(b)). Reading from a later block ($m{=}10$, with $K{=}2$ to keep the total budget of $L$ blocks) also degrades performance.

\subsection{Sampling}
\label{app:abl_sampling}
In training, the features are computed from the same noisy input $\vx_t$ that the second pass denoises, by a first pass that receives no features (\cref{fig:method}(a)). At inference, a single network pass per step computes both the velocity and the features for the next step (\cref{sec:token_space}, \cref{fig:method}(b)). Sampling therefore differs from training in two ways: the features are computed from the previous step's input rather than the current one, and recurrently, by a pass that itself receives forwarded features.
\Cref{tab:single_vs_two_pass} separates these two factors with two-pass variants, in which a separate pass computes the features from either the previous or the current step's input, and either receives the forwarded features (recurrent) or does not.
We find that whether the features are computed from the current or the previous input has little effect, whereas recurrence improves FID substantially.
Our sampler obtains this recurrence at about 60\% of the cost of the two-pass variants, and we use it throughout.

\begin{table}[!ht]
\centering
\footnotesize
\setlength{\tabcolsep}{3pt}
\caption{\textbf{Sampling and recurrence} on SiT-B/2. First row: our sampler. Other rows: two-pass variants, with the features computed in a separate pass from the previous or the current step's input, with (recurrent) or without forwarded features; the last two rows correspond to training. NFE in units of one full forward pass.}
\label{tab:single_vs_two_pass}
\begin{tabular}{@{}cc cc cc@{}}
\toprule
Features from & Recurrent & Steps & NFE & FID$\downarrow$ & FD$_\text{DINOv2}\downarrow$ \\
\midrule
previous step & yes & 199 & 250 & \textbf{19.29} & \textbf{495.2} \\
\midrule
current step & yes & 199 & 398 & 19.59 & 497.0 \\
current step & yes & 125 & 250 & 20.26 & 508.5 \\
previous step & no & 199 & 398 & 26.87 & 605.1 \\
previous step & no & 125 & 250 & 27.63 & 619.1 \\
current step & no & 199 & 398 & 26.28 & 595.0 \\
current step & no & 125 & 250 & 26.68 & 608.2 \\
\bottomrule
\end{tabular}
\end{table}

\section{Inference-Time Knobs}
\label{app:knobs}

In this section, we discuss the inference-time knobs and their effect on our method, both individually (\cref{app:knobs_individual}) and in combination (\cref{app:knobs_combined}).

\subsection{Individual Knobs}
\label{app:knobs_individual}
\label{app:knobs_ckpts}

\begin{figure*}[t]
\centering
\includegraphics[width=\linewidth]{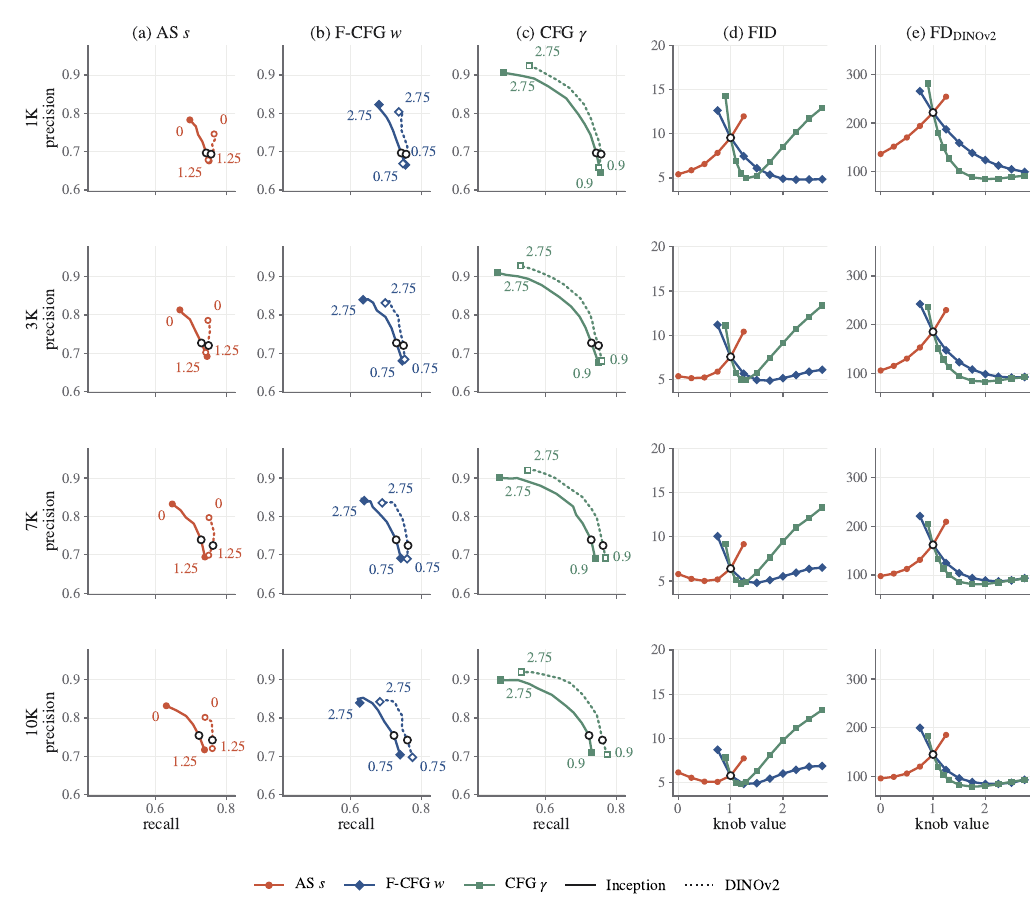}
\caption{\textbf{Inference-time knobs across fine-tuning} on SiT-XL/2 (rows: 1K, 3K, 7K and 10K fine-tuning iterations; Euler, 50 steps, FID-10k). (a)--(c)~Precision vs.\ recall as in \cref{fig:knobs} (solid: Inception, dotted: DINOv2; circle: the trained model, $s{=}w{=}\gamma{=}1$). (d)~FID and (e)~FD$_\text{DINOv2}$ vs.\ knob value. Ranges: $s \in [0, 1.25]$, $w \in [0.75, 2.75]$, $\gamma \in [0.9, 2.75]$. In (a)--(c), the curve ends are labelled with their knob values.}
\label{fig:knobs_ckpts}
\end{figure*}

In \cref{fig:knobs_ckpts}, we repeat the precision/recall analysis of \cref{fig:knobs} at four checkpoints of our 2-epoch fine-tuning of SiT-XL/2, in both Inception and DINOv2 feature spaces, and add the Fr\'echet distance in each space (FID and FD$_\text{DINOv2}$).

\paragraph{CFG.}
\label{app:cfg_ours}
Our method is compatible with CFG. Its behavior is predictable and stable throughout fine-tuning, trading recall for precision in both feature spaces (\cref{fig:knobs_ckpts}(c)). At small scales, it also improves FID (\cref{fig:knobs_ckpts}(d), \cref{tab:cfg-ours}). Of the three knobs, it travels furthest along the precision/recall curve, reaching the highest precision.
The unconditional pass uses the null label and no injected features (\cref{fig:fsg}).

\begin{table}[!ht]
\centering
\footnotesize
\setlength{\tabcolsep}{2.6pt}
\caption{\textbf{CFG on \method} on ImageNet $256{\times}256$ (FID-50k, 250 NFE): our unguided model, with CFG, and our best guided setting from \cref{tab:main}. CFG is applied as for each pre-trained baseline (\cref{tab:sample-config}): over the whole trajectory for DiT and SiT, and on the guidance interval of the REPA baseline for REPA. Here, $w$ is the CFG or F-CFG scale.}
\label{tab:cfg-ours}
\begin{tabular}{l cc ccc ccc}
\toprule
& & & \multicolumn{3}{c}{Inception} & \multicolumn{3}{c}{DINOv2} \\
\cmidrule(lr){4-6} \cmidrule(l){7-9}
Method & $s$ & $w$ & FID$\downarrow$ & P$\uparrow$ & R$\uparrow$ & FD$\downarrow$ & P$\uparrow$ & R$\uparrow$ \\
\midrule
\multicolumn{9}{l}{\textit{DiT-XL/2}} \\
\method & 1 & -- & 3.02 & 0.739 & 0.658 & 96.5 & 0.755 & 0.673 \\
\quad + CFG & 1 & 1.2 & 2.07 & 0.795 & 0.618 & 70.6 & 0.813 & 0.628 \\
\quad + AS + F-CFG & 0.65 & 2.6 & \textbf{1.58} & 0.792 & 0.629 & \textbf{54.9} & 0.813 & 0.658 \\
\midrule
\multicolumn{9}{l}{\textit{SiT-XL/2}} \\
\method & 1 & -- & 1.74 & 0.783 & 0.640 & 77.2 & 0.774 & 0.666 \\
\quad + CFG & 1 & 1.1 & 1.67 & 0.806 & 0.621 & \textbf{67.6} & 0.801 & 0.648 \\
\quad + F-CFG & 1 & 1.6 & \textbf{1.59} & 0.789 & 0.635 & 69.0 & 0.790 & 0.663 \\
\midrule
\multicolumn{9}{l}{\textit{REPA}} \\
\method & 1 & -- & 1.36 & 0.785 & 0.653 & 41.0 & 0.829 & 0.702 \\
\quad + CFG & 1 & 1.1 & 1.34 & 0.790 & 0.653 & \textbf{39.7} & 0.835 & 0.697 \\
\quad + F-CFG & 1 & 1.6 & \textbf{1.30} & 0.785 & 0.657 & \textbf{39.7} & 0.831 & 0.696 \\
\bottomrule
\end{tabular}
\end{table}

\paragraph{F-CFG.}
\label{app:fcfg_vs_cfg}
Our feature-space CFG (\cref{sec:fsg}, illustrated in \cref{fig:fsg}) follows the typical guidance trade-off of precision for recall, except that early in fine-tuning, increasing $w$ costs only a little recall in DINOv2 space (\cref{fig:knobs_ckpts}(b)). It also saturates earlier than CFG: precision plateaus around $0.85$ (Inception) and then decreases, whereas CFG reaches about $0.9$. On class-conditional generation, F-CFG gives our best results in terms of FID (\cref{tab:cfg-ours}), whereas in text-to-image generation CFG performs better. %

\paragraph{Adapter scaling.}
\label{app:as}
As shown in \cref{fig:knobs_ckpts}, adapter scaling (\cref{sec:adapter_scaling}) behaves differently from the guidance knobs in several ways. 

First, its behavior differs between the two feature spaces: in Inception space it shows the standard precision/recall trade-off, whereas in DINOv2 space lowering $s$ can even improve recall early in fine-tuning, and costs relatively little recall later on. 

Second, its effect changes over fine-tuning: later checkpoints reach higher precision in both feature spaces, and the FID-optimal $s$ increases, from $0$ early in fine-tuning to about $0.75$ at 10K (\cref{fig:knobs_ckpts}(d)). Across all knobs, FD$_\text{DINOv2}$ favors higher precision than FID does; for adapter scaling, it is lowest at $s{=}0$ at every checkpoint. Conversely, slightly increasing $s$ above $1$ regains some Inception recall; by doing so, our models outperform the pre-trained models on all reported metrics in both feature spaces (\cref{tab:recall-matched}).
The precision gain of adapter scaling is more modest than that of the two guidance knobs, but it requires no additional network evaluation. 

\begin{figure*}[t]
\centering
\includegraphics[width=\textwidth]{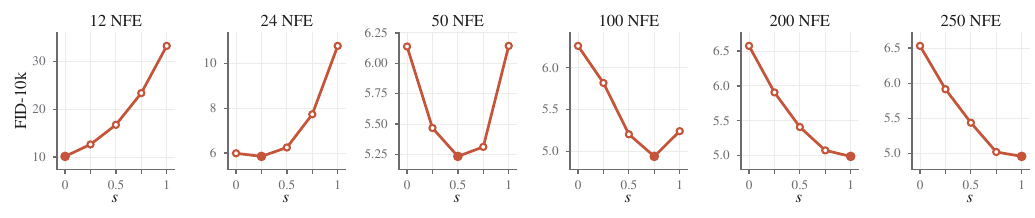}
\caption{\textbf{FID vs.\ adapter scale at each sampling budget} for SiT-XL/2 (Euler, FID-10k), from 12 to 250 NFE; filled markers: the best $s$. Each panel has its own FID scale. The comparison with the pre-trained model and CFG at low sampling budgets is in \cref{fig:lownfe50k}.}
\label{fig:lownfe}
\end{figure*}

Finally, guidance methods add a term to the denoising update, either a classifier gradient~\cite{dhariwal2021diffusion} or an extrapolation away from a weaker prediction~\cite{ho2022classifier,karras2024guiding,hong2023improving,ahn2024self}. Adapter scaling does neither: it only rescales the strength of the trained LoRA weights, as is common practice with LoRA adapters (\eg, the adapter weight scale in the Diffusers library \cite{von-platen-etal-2022-diffusers}) and keeps the standard sampler update. We therefore do not consider it a form of guidance, but an inference-time knob: lowering $s$ consistently raises precision, while its optimal value under distribution-level metrics depends on the metric, the fine-tuning stage (\cref{fig:knobs_ckpts}) and the sampling budget (\cref{fig:lownfe}).

\paragraph{Adapter scale across sampling budgets.}
\label{app:lownfe}
\Cref{fig:lownfe} shows how the best adapter scale depends on the sampling budget: it increases steadily with the number of function evaluations, from $s{=}0$ at 12 NFE, through intermediate values, to the fully fine-tuned model ($s{=}1$) at 200 and 250 NFE.
A possible explanation for the advantage of lower adapter scales at low budgets is that they sample along straighter trajectories (\cref{sec:discussion,app:straightness}), which reduce discretization errors. Samples at 16 NFE with $s{=}0$ are shown in \cref{fig:lownfe-qual}.

\begin{table}[t]
\centering
\footnotesize
\setlength{\tabcolsep}{4pt}
\caption{\textbf{Recall-matched comparison} on ImageNet $256{\times}256$ without guidance (FID-50k, 250 NFE). For our models, the adapter scale $s > 1$ is set so that the Inception recall matches or exceeds that of the pre-trained model.}
\label{tab:recall-matched}
\begin{tabular}{l c ccc ccc}
\toprule
& & \multicolumn{3}{c}{Inception} & \multicolumn{3}{c}{DINOv2} \\
\cmidrule(lr){3-5} \cmidrule(l){6-8}
Method & $s$ & FID$\downarrow$ & P$\uparrow$ & R$\uparrow$ & FD$\downarrow$ & P$\uparrow$ & R$\uparrow$ \\
\midrule
\multicolumn{8}{l}{\textit{DiT-XL/2}} \\
Pre-trained & -- & 9.70 & 0.664 & 0.672 & 208.5 & 0.677 & 0.653 \\
\rowcolor{chaining} \method & 1.3 & \textbf{6.73} & \textbf{0.678} & \textbf{0.680} & \textbf{150.2} & \textbf{0.718} & \textbf{0.674} \\
\midrule
\multicolumn{8}{l}{\textit{SiT-XL/2}} \\
Pre-trained & -- & 8.67 & 0.684 & 0.669 & 229.3 & 0.673 & 0.640 \\
\rowcolor{chaining} \method & 1.35 & \textbf{2.93} & \textbf{0.734} & \textbf{0.675} & \textbf{117.6} & \textbf{0.737} & \textbf{0.670} \\
\midrule
\multicolumn{8}{l}{\textit{REPA}} \\
Pre-trained & -- & 6.00 & 0.702 & 0.682 & 147.0 & 0.718 & 0.694 \\
\rowcolor{chaining} \method & 1.25 & \textbf{2.52} & \textbf{0.733} & \textbf{0.687} & \textbf{72.0} & \textbf{0.785} & \textbf{0.713} \\
\bottomrule
\end{tabular}
\end{table}

\subsection{Combining Knobs}
\label{app:knobs_combined}
\begin{figure*}[t]
\centering
\includegraphics[width=\textwidth]{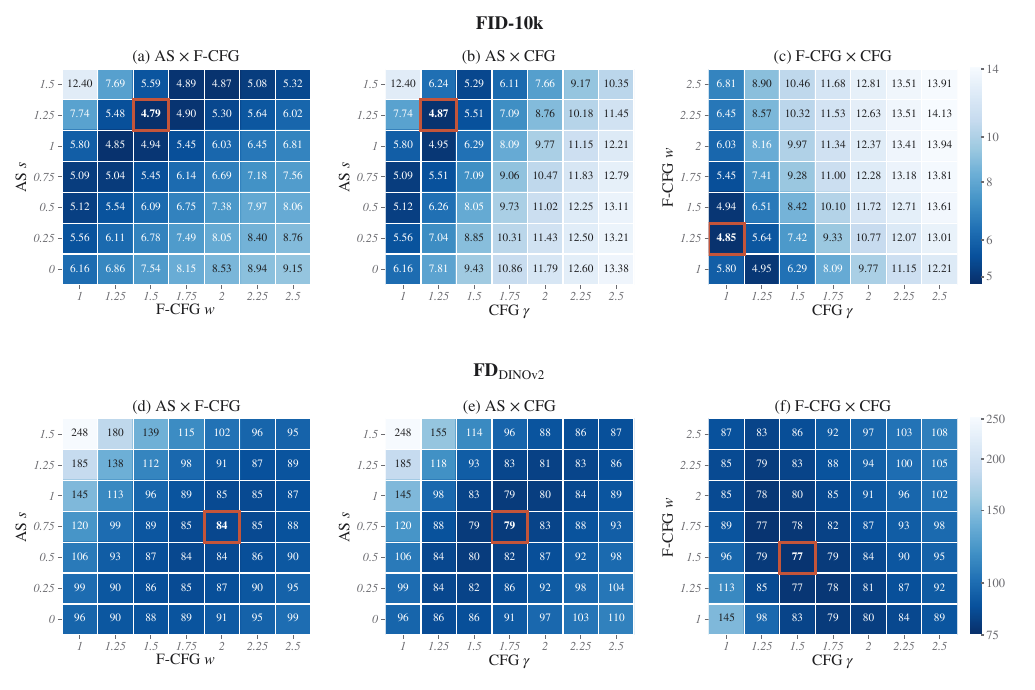}
\caption{\textbf{Combining inference-time knobs} on SiT-XL/2 after 10K fine-tuning iterations (Euler, 50 steps, 10K samples): FID (top) and FD$_\text{DINOv2}$ (bottom) for AS $\times$ F-CFG, AS $\times$ CFG, and F-CFG $\times$ CFG at $s{=}1$. Darker is better, with one color scale per row; boxes mark the best setting of each panel. Guided settings use additional network evaluations.}
\label{fig:knobs_pairs}
\end{figure*}

Our cosine-similarity analysis (\cref{fig:corr_cos}) shows that the three knobs induce different corrections in velocity space; in particular, the corrections of AS and F-CFG are nearly orthogonal in the second half of sampling. We therefore examine combining pairs of knobs (\cref{fig:knobs_pairs}). In terms of FID, the best setting combines AS and F-CFG, whereas for FD$_\text{DINOv2}$ the best setting combines the two guidance scales. In practice, we often apply F-CFG only in the second half of sampling (\cref{tab:sample-config}), which also skips its unconditional pass in the first half and thus leaves more sampling steps at a fixed NFE.

\paragraph{Protocol for \cref{fig:corr_cos}.}
We use SiT-XL/2 after 1K fine-tuning iterations, 512 ImageNet validation images and 20 values of $t$ ($t{=}1$: data).
For each knob, we compute its velocity correction relative to our default velocity $\vv_1$ (adapter scale $s{=}1$, conditional features), oriented toward higher precision:
\begin{itemize}
\item AS: $\vDelta_\mathrm{AS} = \vv(s{=}0) - \vv_1$;
\item F-CFG: $\vDelta_\mathrm{F\mbox{-}CFG} = \vv(w{=}2) - \vv_1$;
\item CFG: $\vDelta_\mathrm{CFG} = \vv_1 - \vv_u$, where $\vv_u$ is the unconditional velocity (null label, no injected features).
\end{itemize}
We report the cosine similarity between each pair of corrections, averaged over images.

\section{Analyses}
\label{app:analyses}

We provide the protocols and further results of the analyses in the main paper: the semantics of the injected features (\cref{app:features}), trajectory straightness (\cref{app:straightness}), the effect of the adapter on the features (\cref{app:cancellation}), and the search for different enhancing features (\cref{app:token_space}).

\subsection{The Injected Features}
\label{app:features}
\paragraph{PCA (\cref{fig:z_pca}).} We use SiT-XL/2 after 1K fine-tuning iterations, with the true class label. For each image, we noise its latent to $t{=}0.3$ with a single noise draw and compute, from the same $\vx_t$, the input tokens of the pre-trained model, $E(\vx_t)$, and the features $\vf$. We project each $16{\times}16$ token grid onto its own first three principal components and use them as the RGB channels, each rescaled to $[0,1]$ by its minimum and maximum over the grid. The clean image is shown for reference only; it is not an input to either map.

\begin{figure}[h]
\centering
\includegraphics[width=0.65\linewidth]{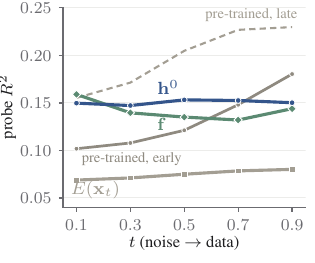}
\caption{\textbf{Linear probe $R^2$} of DINOv2 features of the clean image vs.\ noise level $t$, for the pre-trained input tokens $E(\vx_t)$, $\vf$, our input $\vh^0$, and the pre-trained model's early blocks (mean over blocks 1--4) and late blocks (dashed); SiT-XL/2 after 1K fine-tuning iterations.}
\label{fig:probe_blocks}
\end{figure}

\paragraph{Linear probes (\cref{fig:z_pca,fig:probe_blocks}).} We use every 10th ImageNet class (100 classes), with 25 training and 5 validation images per class from the ImageNet training set and 10 test images per class from the validation set. The targets are the DINOv2 ViT-B/14 \cite{oquab2023dinov2} patch features of the clean image, at $224$ pixels, which gives the same $16{\times}16$ grid as the model's tokens. For each token source, we fit a ridge regression from each token to the DINOv2 feature at its position, select the ridge strength on the validation images, and report $R^2$ on the test images. The token sources are the pre-trained model's input tokens $E(\vx_t)$, the features $\vf$ alone, their sum $\vh^0 = E(\vx_t) + \vf$ (the input of the fine-tuned model), and, for reference, the outputs of blocks 16, 20, 24 and 28 of the pre-trained model (dashed line: the average $R^2$ of the probes on these four blocks).

\Cref{fig:probe_blocks} compares the probes on $\vf$ and $\vh^0$ with probes on the outputs of the pre-trained model's first blocks (the average $R^2$ of the probes on blocks 1--4), which, unlike $E(\vx_t)$, already receive the class label through adaLN~\cite{peebles2023scalable}.
At high noise, the input of our model $\vh^0$ is more semantically informative than all of them; closer to the data, the pre-trained model's early blocks overtake it.

\subsection{Trajectory Straightness}
\label{app:straightness}

\begin{figure}[t]
\centering
\includegraphics[width=\linewidth]{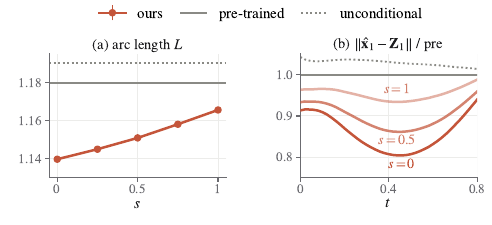}
\caption{\textbf{Trajectory straightness} of SiT-XL/2 (Euler, 50 steps, 1024 paired samples) vs.\ the adapter scale $s$. (a)~Arc-chord ratio $L$. (b)~Distance of the clean-sample prediction $\hat{\vx}_1$ from the final sample $\vZ_1$, relative to the pre-trained model.}
\label{fig:straightness-full}
\end{figure}

\Cref{fig:straightness} measures the straightness of 1024 trajectories with 50 Euler steps, from the same initial noise and labels for every model, using the rectified-flow straightness~\cite{liu2022flow}
\begin{equation}
\mathcal{S} = \int_0^1 \tfrac{1}{D}\|(\vZ_1 - \vZ_0) - \vv_t\|^2\,dt,
\end{equation}
where $\vZ_0$ and $\vZ_1$ are the endpoints of the trajectory, $\vv_t$ is the velocity predicted at $\vZ_t$, and $D$ is the latent dimension ($\mathcal{S}{=}0$ for a straight path); we approximate the integral by the mean over the 50 sampling steps.
In \cref{fig:straightness-full}, we report two additional metrics on the same trajectories. All three metrics are computed per trajectory and averaged over the 1024 trajectories.

\paragraph{Arc-chord ratio.} The arc-chord ratio
\begin{equation}
L = \frac{\int_0^1 \|\vv_t\|\,dt}{\|\vZ_1 - \vZ_0\|}
\end{equation}
measures the length of a trajectory relative to the shortest possible path ($L{=}1$ for a straight line). Our model shortens the excess length $L-1$ of the pre-trained model's trajectories by 8\% at $s{=}1$ and by 22\% at $s{=}0$.

\paragraph{Commitment.} We measure how early the model commits to its final sample: at each step, the distance between the clean-sample prediction
\begin{equation}
\hat{\vx}_1 = \vZ_t + (1-t)\,\vv_t
\end{equation}
and the trajectory's final sample $\vZ_1$, normalized by the chord length $\|\vZ_1 - \vZ_0\|$ so that all trajectories contribute equally. We show it relative to the pre-trained model at the same $t$, which factors out the decrease that all models share toward the data end: values below $1$ mean that the prediction is closer to where the trajectory ends than that of the pre-trained model. Our model is below $1$ throughout, most clearly in the middle of sampling ($t \approx 0.45$), where the prediction is 7\% closer at $s{=}1$ and 20\% closer at $s{=}0$. Near the data end, both distances vanish.

\subsection{Adapter Effect on the Forwarded Features}
\label{app:cancellation}

\paragraph{Protocol.} For \cref{fig:cancellation}, we use our SiT-XL/2 model after 10K fine-tuning iterations and 512 ImageNet validation images with their true labels, each noised to 8 noise levels with one fixed noise draw.
For each noisy input $\vx_t$, we compute the features $\vf$ from $\vx_t$ itself with the first pass of the fine-tuned model, as in training (\cref{fig:method}(a)), and use these same features in every pass below, so that all velocities see identical features.
We compare three velocities:
\begin{itemize}
\item the pre-trained network without features, $\vv_\theta(\vx_t)$;
\item the pre-trained network with the features added to its input, $\vv_\theta(\vx_t; \vf)$ (our model at $s{=}0$);
\item the fine-tuned network, $\vv_{\theta,\varphi}(\vx_t; \vf)$ ($s{=}1$).
\end{itemize}
This splits the total change of the fine-tuned model into the effect of the features and the effect of the adapter on top of them:
\begin{equation}
\begin{aligned}
\vDelta_f &= \vv_\theta(\vx_t; \vf) - \vv_\theta(\vx_t), \\
\vDelta_\varphi &= \vv_{\theta,\varphi}(\vx_t; \vf) - \vv_\theta(\vx_t; \vf).
\end{aligned}
\end{equation}
\Cref{fig:cancellation} shows how much of $\vDelta_f$ remains in the fine-tuned model: the component of its total change, $\vv_{\theta,\varphi}(\vx_t; \vf) - \vv_\theta(\vx_t) = \vDelta_f + \vDelta_\varphi$, along $\vDelta_f$, in units of $\|\vDelta_f\|$,
\begin{equation}
\frac{\langle \vv_{\theta,\varphi}(\vx_t; \vf) - \vv_\theta(\vx_t),\, \vDelta_f \rangle}{\|\vDelta_f\|^2}
\end{equation}
($1$: the effect of the features is fully kept; $0$: fully cancelled).

\begin{figure}[!ht]
\centering
\includegraphics[width=0.6\linewidth]{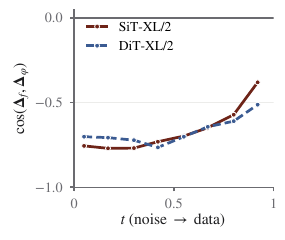}
\caption{\textbf{Adapter effect on the forwarded features}: cosine similarity between the effect of the features, $\vDelta_f$, and that of the adapter, $\vDelta_\varphi$, for our final SiT-XL/2 and DiT-XL/2 models.}
\label{fig:cancellation-app}
\end{figure}

\paragraph{The adapter points against the features.} Using the same protocol, \cref{fig:cancellation-app} shows the cosine similarity between $\vDelta_f$ and $\vDelta_\varphi$, \ie, the direction of the adapter's change relative to that of the features. The two changes are strongly anti-aligned, especially in the noisier half of sampling. Since the adapter's change is also smaller than that of the features, it undoes only part of $\vDelta_f$, roughly half in the noisier half of sampling (\cref{fig:cancellation}).

We repeat the analysis for our fine-tuned DiT-XL/2 (using its noise prediction in place of the velocity), which shows the same anti-alignment (\cref{fig:cancellation-app}); at high noise, its adapter even undoes most (about 90\%) of $\vDelta_f$.

\subsection{Enhancing Features}
\label{app:token_space}
\paragraph{Protocol.} We provide details on the analysis of different enhancing features in \cref{par:diff_features} (``Different enhancing features exist''). We fine-tune SiT-B/2 with our default configuration (\cref{app:ablations}) for 500 iterations, from four random initializations of the projector's output layer. In each run, the final linear layer of $\psi$ is initialized as $g\,W_{\text{rand}}$, where $W_{\text{rand}}$ is a different random orthogonal matrix in each run and $g$ is a learned scalar gain initialized to zero, trained with a $10\times$ learning rate so that the features can grow within the short run. Training therefore starts exactly from the pre-trained model, as with our zero initialization. To compare the features of two runs, we compute both on the same held-out noisy inputs and report their per-token cosine similarity, averaged over tokens and images, at each noise level.

\begin{figure}[!ht]
\centering
\includegraphics[width=0.6\linewidth]{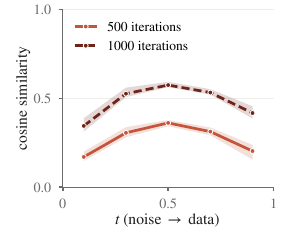}
\caption{\textbf{Different enhancing features.} Per-token cosine similarity between the features of four SiT-B/2 runs from different random initializations, vs.\ noise level; line: mean over the six pairs of runs, band: their range.}
\label{fig:seeds-cos}
\end{figure}

\paragraph{Results.} All four runs improve the pre-trained model by a similar margin, both at $s{=}1$ and at $s{=}0$ (FID-10k about 19 at $s{=}0$, \ie, with the pre-trained weights and the forwarded features as additional input, compared to 31.7 for the pre-trained model). Yet their features differ substantially: the cosine similarity between the features of different runs is low at every noise level, highest at intermediate noise (\cref{fig:seeds-cos}). Longer fine-tuning makes the features of different runs more similar, at a similar FID, but they remain far from identical. Many different features can therefore enhance the pre-trained model.

\section{Comparison with Correction Training}
\label{app:correction}

Concurrently with our work, Correction Training (CT)~\cite{ahn2026correction} jointly fine-tunes the denoiser and a separate corrector, a full copy of the pre-trained network that refines the denoiser's clean-sample prediction. The corrector is trained for a single correction step, but applying it more times at inference than during training (\eg, twice per step for SiT-XL/2 and five times for REPA) significantly improves unguided generation.
Conversely, we keep the pre-trained weights frozen and train only a projector and a LoRA adapter, which forward the network's own late-layer features to the next sampling step.
We compare the two methods empirically on SiT-XL/2 and REPA, the backbones we share and for which CT released checkpoints. We sample its released checkpoints with their stated inference protocol (number of denoising and correction steps, and the interval on which correction is applied), and both methods without guidance; we score both with our evaluation protocol (\cref{app:implementation}).
\method achieves a better FID and FD$_\text{DINOv2}$ on both backbones (\cref{tab:correction}), with 4--10$\times$ fewer fine-tuning updates and about $8\times$ fewer trainable parameters than CT.

\begin{table}[h]
\centering
\footnotesize
\setlength{\tabcolsep}{3pt}
\caption{\textbf{Comparison with Correction Training} (CT)~\cite{ahn2026correction} on ImageNet $256{\times}256$ without guidance (FID-50k, about 250 NFE). Params: trainable parameters; Updates: fine-tuning iterations at batch size 256. Ours {\setlength{\fboxsep}{1pt}\colorbox{chaining}{shaded}}.}
\label{tab:correction}
\begin{tabular}{@{}l cc ccc ccc@{}}
\toprule
& & & \multicolumn{3}{c}{Inception} & \multicolumn{3}{c}{DINOv2} \\
\cmidrule(lr){4-6} \cmidrule(l){7-9}
Method & Params & Updates & FID$\downarrow$ & P$\uparrow$ & R$\uparrow$ & FD$\downarrow$ & P$\uparrow$ & R$\uparrow$ \\
\midrule
\multicolumn{9}{l}{\textit{SiT-XL/2}} \\
CT & 1.35B & 100K & 1.95 & \textbf{0.811} & 0.605 & 81.1 & \textbf{0.794} & 0.653 \\
\rowcolor{chaining} \method & 161M & 10K & \textbf{1.74} & 0.783 & \textbf{0.640} & \textbf{77.2} & 0.774 & \textbf{0.666} \\
\midrule
\multicolumn{9}{l}{\textit{REPA}} \\
CT & 1.35B & 50K & 1.41 & \textbf{0.793} & 0.641 & 50.1 & 0.821 & 0.698 \\
\rowcolor{chaining} \method & 161M & 12K & \textbf{1.36} & 0.785 & \textbf{0.653} & \textbf{41.0} & \textbf{0.829} & \textbf{0.702} \\
\bottomrule
\end{tabular}
\end{table}

\section{Qualitative Results}
\label{app:qual}
\label{app:qual512}
\label{app:t2i}

In this section, we present additional qualitative examples and comparisons. 

\begin{figure*}[t]
\centering
\includegraphics[width=\textwidth]{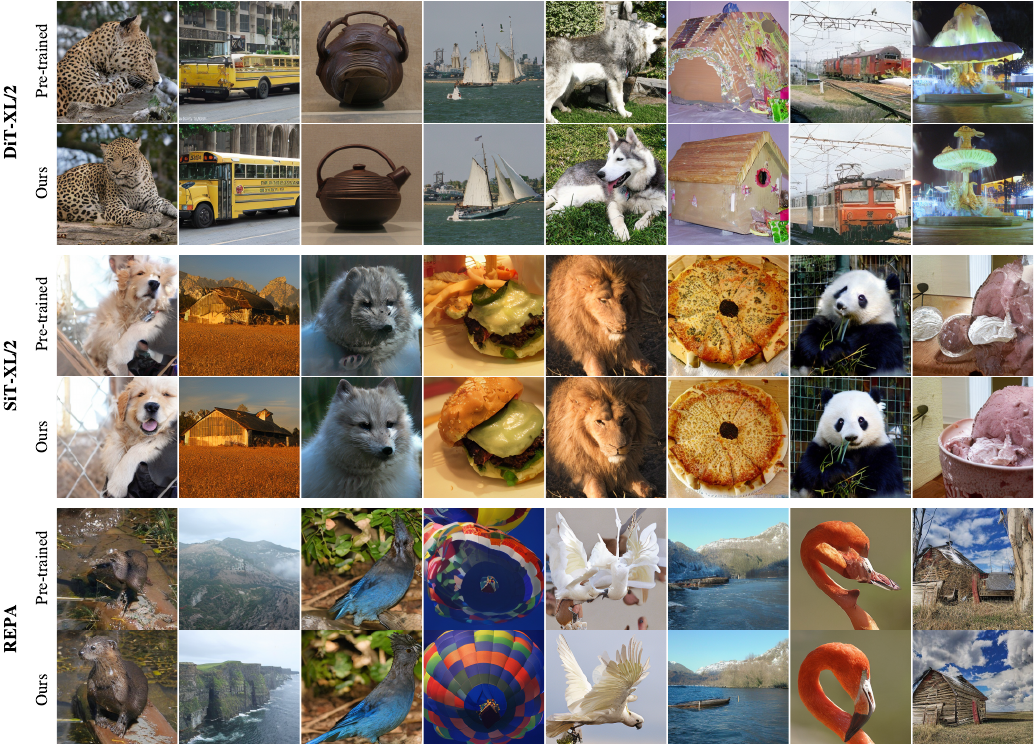}
\caption{\textbf{Additional qualitative comparison} on ImageNet $256{\times}256$ without guidance: pre-trained models (top rows) and \method ($s{=}1$, bottom rows).}
\label{fig:qual-app}
\end{figure*}

\begin{figure*}[t]
\centering
\includegraphics[width=\textwidth]{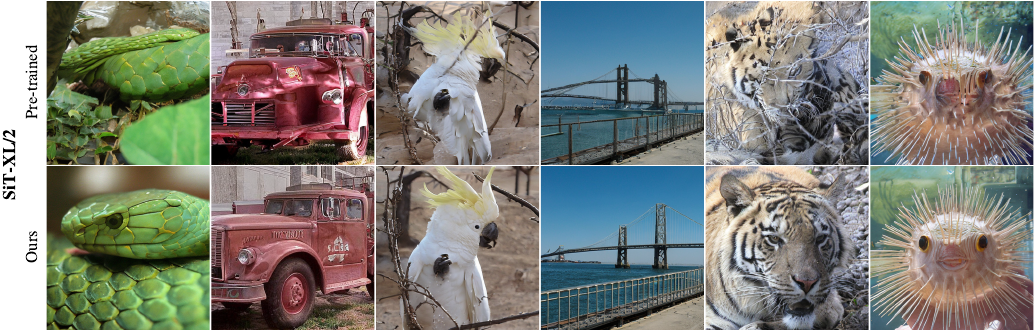}
\caption{\textbf{Qualitative comparison on ImageNet $512{\times}512$} without guidance: pre-trained SiT-XL/2 (top) and \method ($s{=}1$, bottom).}
\label{fig:qual-512}
\end{figure*}

\begin{figure*}[t]
\centering
\includegraphics[width=\textwidth]{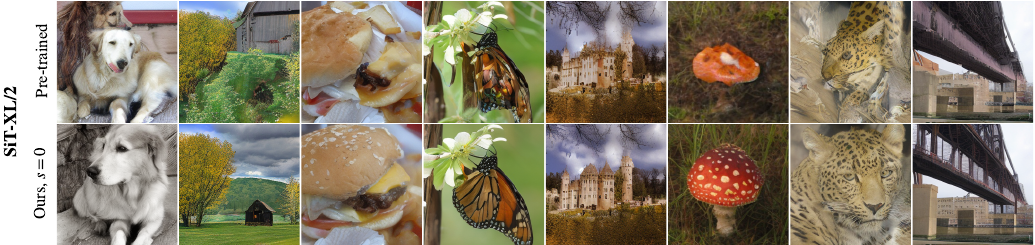}
\caption{\textbf{Low-NFE samples} of SiT-XL/2 without guidance: the pre-trained model at 16 NFE (16 Euler steps, top) and \method with adapter scaling ($s{=}0$) at 15.6 NFE (12 Euler steps, bottom).}
\label{fig:lownfe-qual}
\end{figure*}

\Cref{fig:qual-app}, similarly to \cref{fig:qual-main}, shows significant qualitative improvements for all backbones: for the same noise and class, where the unguided pre-trained models produce poor structure and unclear objects, our models produce coherent, well-formed objects with crisp details and realistic textures, while maintaining the overall composition, structure and colors. \Cref{fig:qual-512} shows the same at $512{\times}512$, and \cref{fig:lownfe-qual} at a low sampling budget of about 16 NFE.

\begin{figure*}[t]
\centering
\includegraphics[width=\linewidth]{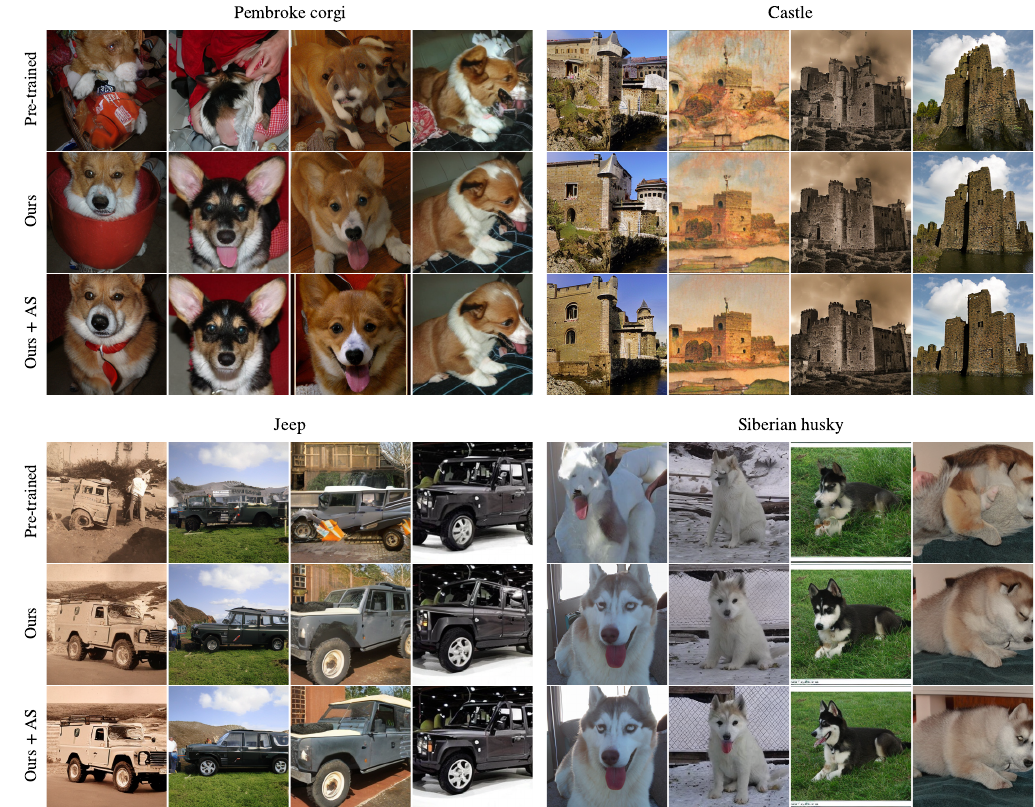}
\caption{\textbf{Sample diversity.} Unguided SiT-XL/2 samples from four different initial noises per class (columns), shared across rows. Qualitatively, our model repairs the pre-trained samples while keeping their overall layout, style and diversity, both without (Ours, $s{=}1$) and with adapter scaling (Ours + AS, $s{=}0$); adapter scaling occasionally improves image quality further.}
\label{fig:diversity-full}
\end{figure*}

In \cref{fig:diversity-full}, we show samples from several initial noises per class for the pre-trained SiT-XL/2, our model, and our model with adapter scaling ($s{=}0$): our method repairs the artifacts of the pre-trained samples while keeping their style, layout, and diversity, and adapter scaling occasionally improves image quality further.

\begin{figure*}[p]
\centering
\includegraphics[width=\textwidth]{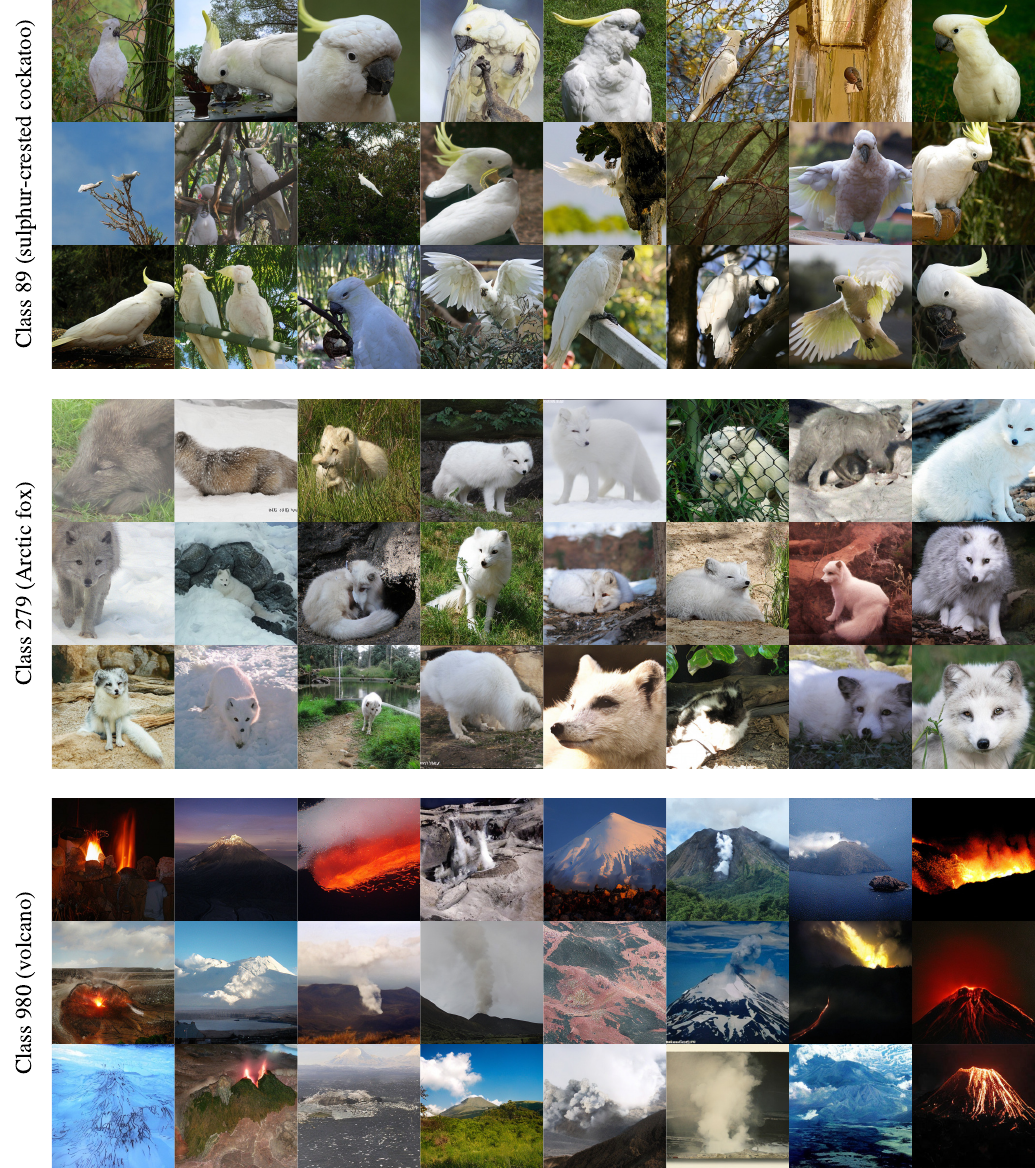}
\caption{\textbf{Uncurated samples} of \method on DiT-XL/2 ($s{=}1$, no guidance).}
\label{fig:uncurated-dit}
\end{figure*}

\begin{figure*}[p]
\centering
\includegraphics[width=\textwidth]{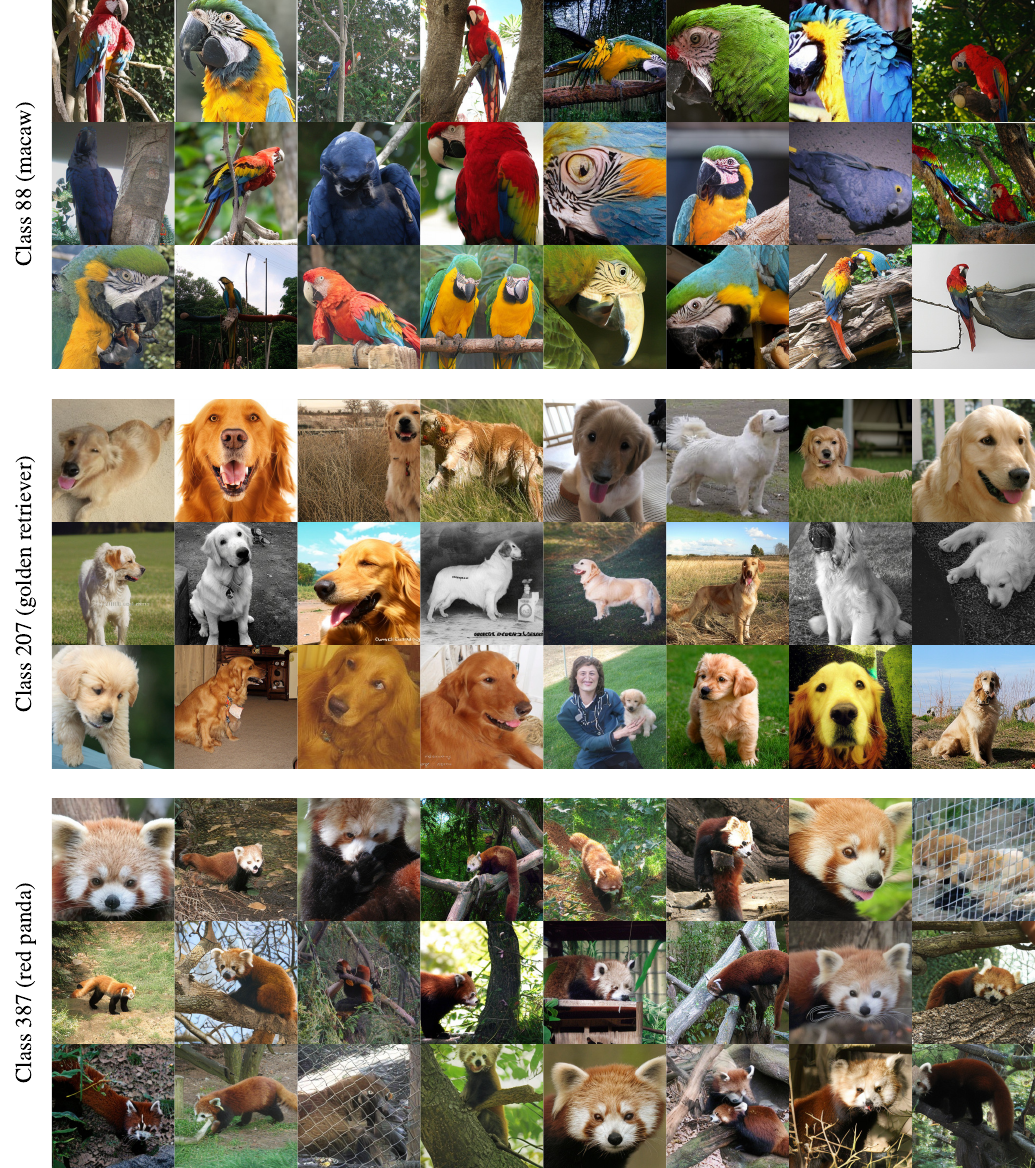}
\caption{\textbf{Uncurated samples} of \method on SiT-XL/2 ($s{=}1$, no guidance).}
\label{fig:uncurated-sit}
\end{figure*}

\begin{figure*}[p]
\centering
\includegraphics[width=\textwidth]{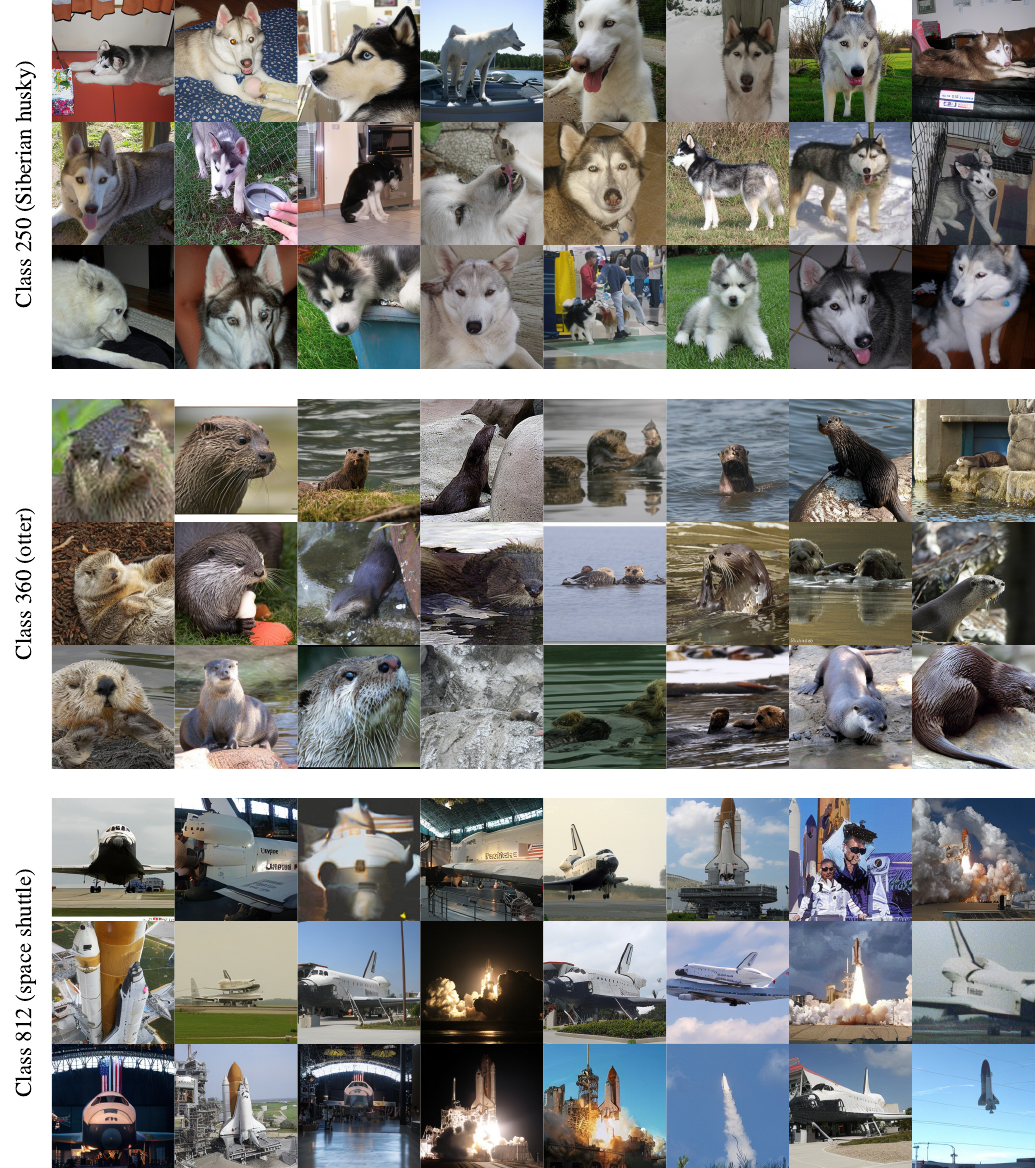}
\caption{\textbf{Uncurated samples} of \method on REPA ($s{=}1$, no guidance).}
\label{fig:uncurated-repa}
\end{figure*}

\begin{figure*}[p]
\centering
\includegraphics[width=\textwidth]{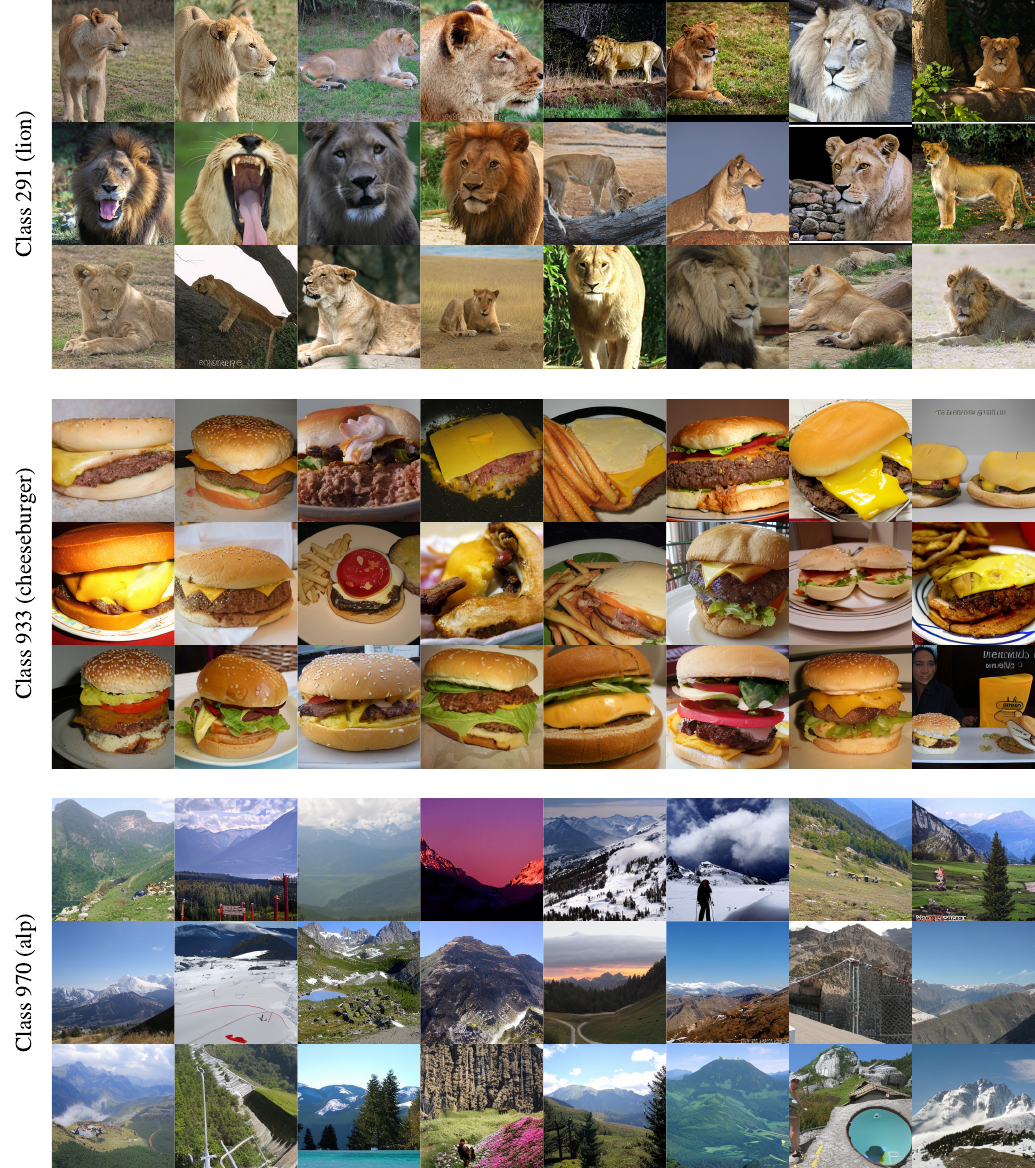}
\caption{\textbf{Uncurated samples} of \method on SiT-XL/2 with adapter scaling ($s{=}0.5$, no guidance).}
\label{fig:uncurated-sit-s0p5}
\end{figure*}

\begin{figure*}[p]
\centering
\includegraphics[width=\textwidth]{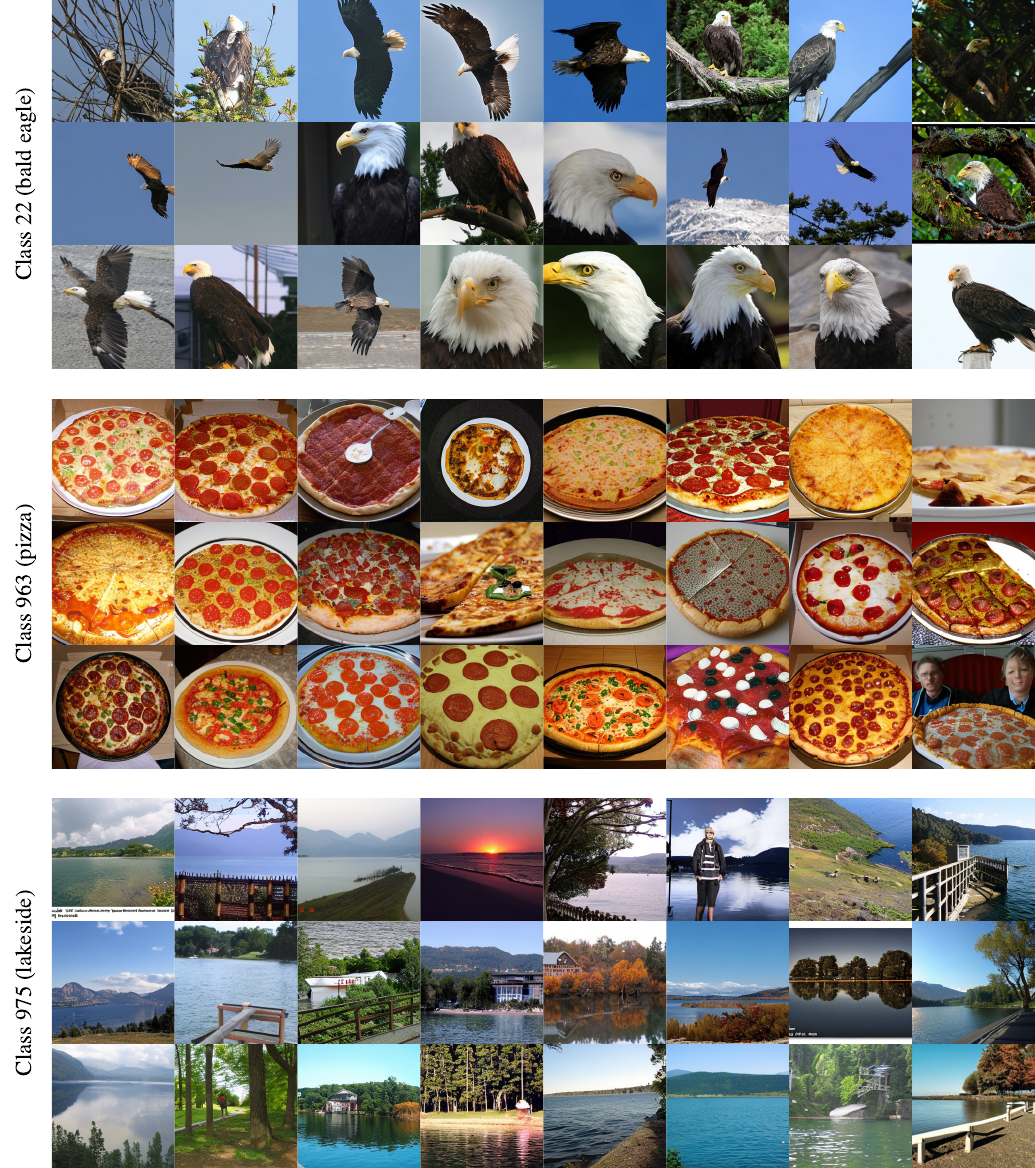}
\caption{\textbf{Uncurated samples} of \method on SiT-XL/2 with adapter scaling ($s{=}0$, no guidance).}
\label{fig:uncurated-sit-s0}
\end{figure*}

\begin{figure*}[p]
\centering
\includegraphics[width=\textwidth]{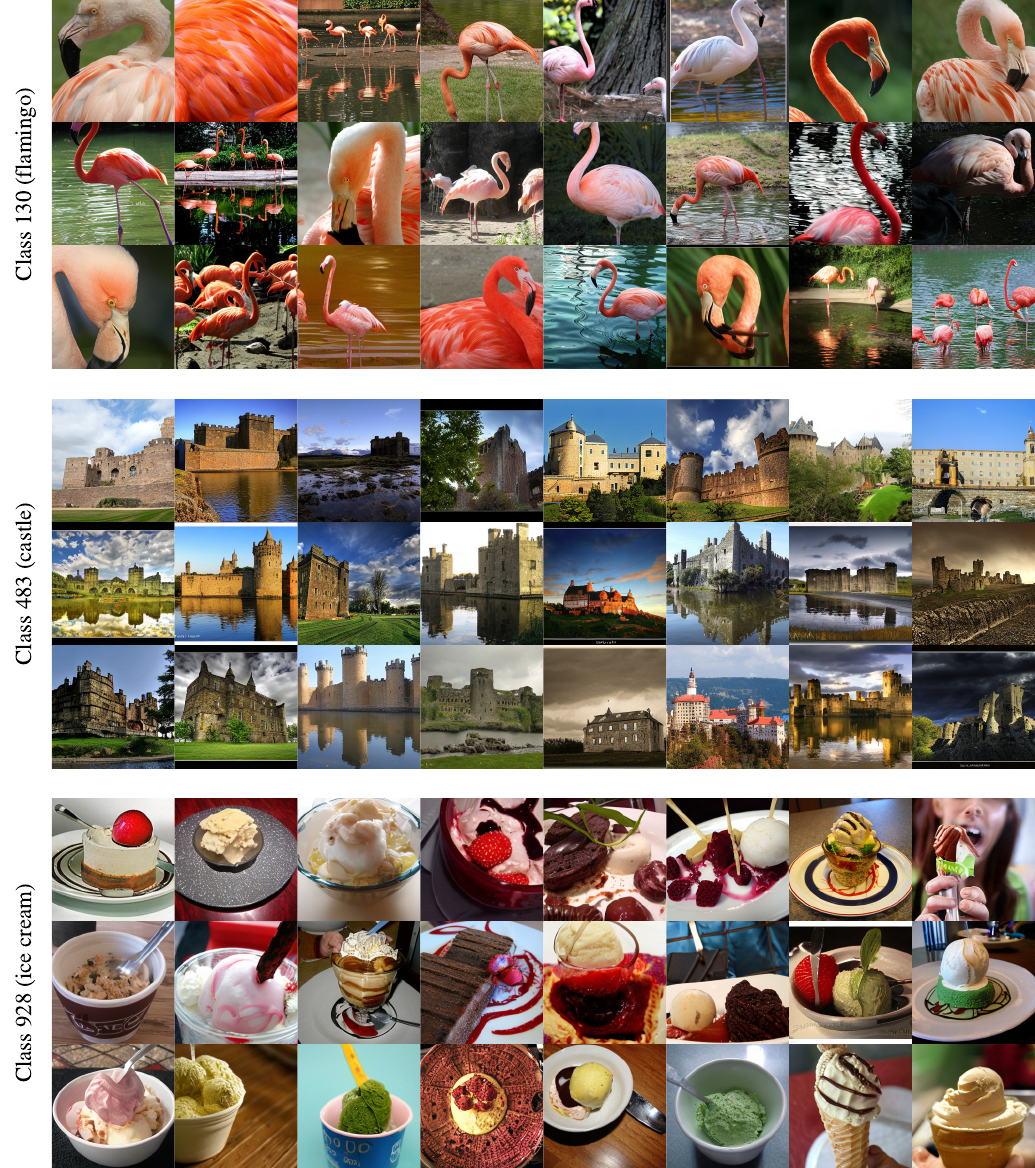}
\caption{\textbf{Uncurated samples} of \method on SiT-XL/2 with F-CFG ($s{=}1$, $w{=}2$ at all $t$).}
\label{fig:uncurated-sit-fcfg}
\end{figure*}

\begin{figure*}[p]
\centering
\includegraphics[width=\textwidth]{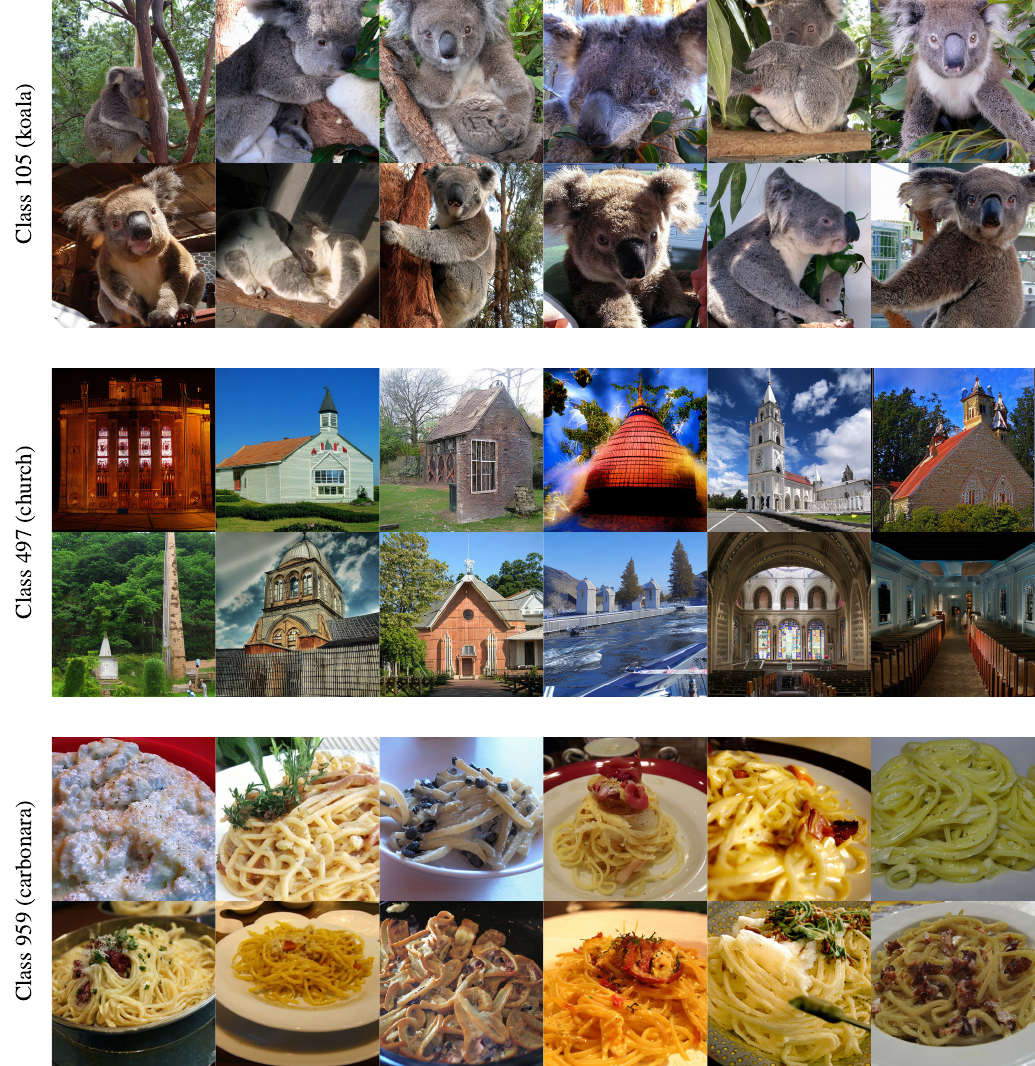}
\caption{\textbf{Uncurated samples} of \method on SiT-XL/2 at $512{\times}512$ ($s{=}1$, no guidance).}
\label{fig:uncurated-sit512}
\end{figure*}

\Cref{fig:uncurated-dit,fig:uncurated-sit,fig:uncurated-repa} show uncurated samples of our fine-tuned models, \cref{fig:uncurated-sit-s0p5,fig:uncurated-sit-s0,fig:uncurated-sit-fcfg} uncurated samples of SiT-XL/2 with adapter scaling ($s{=}0.5$ and $s{=}0$) and with F-CFG ($w{=}2$), and \cref{fig:uncurated-sit512} uncurated $512{\times}512$ samples.

\begin{figure*}[t]
\centering
\includegraphics[width=\textwidth]{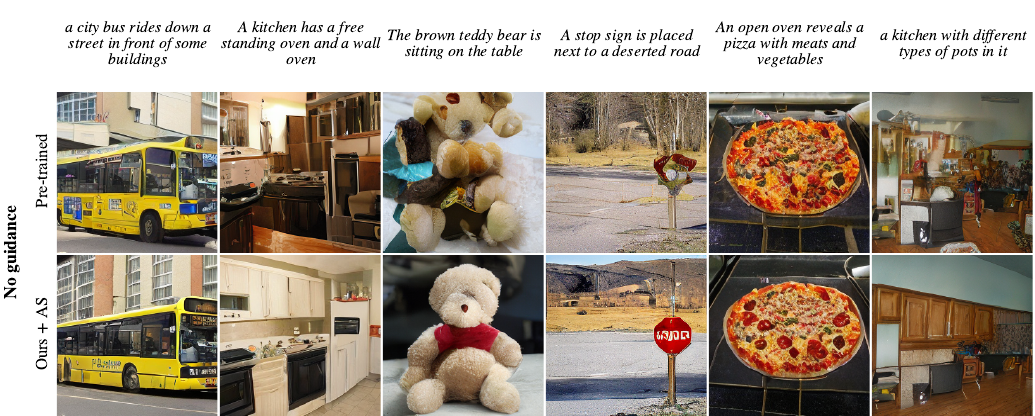}
\caption{\textbf{Text-to-image samples} of MMDiT on COCO prompts without guidance: the pre-trained model (top) and our model with adapter scaling ($s{=}0.2$, bottom), from the same prompt and initial noise, with an Euler ODE solver at 250 NFE.}
\label{fig:t2i-qual}
\end{figure*}

Finally, \cref{fig:t2i-qual} shows unguided text-to-image comparisons (\cref{sec:t2i_exp}): our model with adapter scaling achieves far better image quality than the pre-trained MMDiT.

\paragraph{Protocols.} In all comparisons, the pre-trained and the fine-tuned model of each pair start from the same initial noise. For SiT-XL/2 and REPA, we use a deterministic Euler ODE solver with 250 steps (except in the low-NFE comparison), and for DiT-XL/2 its DDPM ancestral sampler with 250 steps, with the per-step noise shared between the two models. The uncurated samples use the samplers of \cref{tab:sample-config} at 250 NFE.

